\documentclass[10pt,twocolumn,letterpaper]{article}
\usepackage[pagenumbers]{cvpr}

\usepackage{microtype}

\usepackage{colortbl}
\usepackage{tabularx}
\usepackage{multirow}
\definecolor{rankfirst}{HTML}{F2B3B3}
\definecolor{ranksecond}{HTML}{F5CAA0}
\definecolor{rankthird}{HTML}{F6E7AA}
\newcommand{\rankfirst}[1]{\cellcolor{rankfirst}\textbf{#1}}
\newcommand{\ranksecond}[1]{\cellcolor{ranksecond}#1}
\newcommand{\rankthird}[1]{\cellcolor{rankthird}#1}

\usepackage{stfloats}
\definecolor{cvprblue}{rgb}{0.21,0.49,0.74}
\definecolor{projectpink}{HTML}{ED018B}
\definecolor{projectcyan}{HTML}{00FFFF}
\usepackage[colorlinks,allcolors=cvprblue]{hyperref}

\makeatletter
\patchcmd{\@maketitle}{\vspace*{24pt}}{\vspace*{9pt}}{}{\errmessage{Title spacing patch failed}}
\makeatother

\title{CoReSplat: Coverage-Aware Scaffold Refinement for\\
Feed-Forward 3D Gaussian Splatting}
\newcommand{\paperauthors}[1]{Haoren Zheng, Ruisi Zhao, Zechuan Zhang, Zongxin Yang#1, Yi Yang}
\author{\paperauthors{\thanks{Zongxin Yang is the corresponding author.}\hspace{.3em}}\\
ReLER, CCAI, Zhejiang University\\
{\small\texttt{\{haorenzheng, zhaors00, zechuan, yangzongxin.ai, yangyics\}@zju.edu.cn}}\\
{\small\setlength{\fboxsep}{1.5pt}\setlength{\fboxrule}{0.6pt}%
\href{https://zhroyn.github.io/coresplat_page}{\fcolorbox{projectcyan}{white}{%
\textcolor{projectpink}{\texttt{https://zhroyn.github.io/coresplat\_page}}}}}}
\hypersetup{
  pdftitle={CoReSplat: Coverage-Aware Scaffold Refinement for Feed-Forward 3D Gaussian Splatting},
  pdfauthor={\paperauthors{}}
}

\AddToHook{cmd/@maketitle/after}{%
  \vspace{-10pt}
  \begin{minipage}{\textwidth}
  \centering
  \captionsetup{hypcap=false}
  \includegraphics[width=\linewidth]{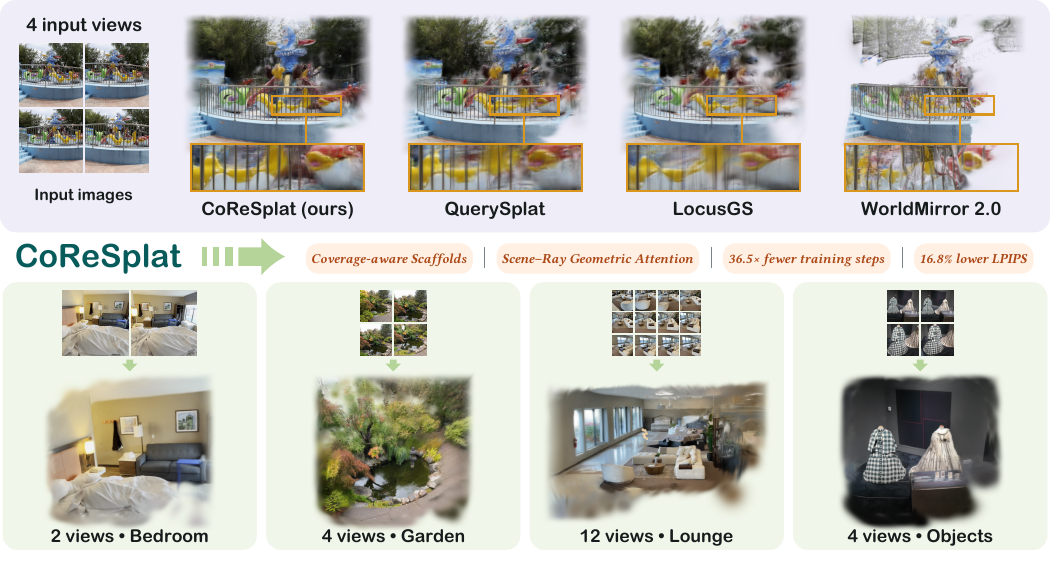}
  \par\vspace{-5pt}
  \captionof{figure}{\textbf{Feed-forward Gaussian reconstruction from sparse multi-view inputs.}
  Top: four-view reconstructions by CoReSplat, QuerySplat~\cite{li2026querysplat}, LocusGS~\cite{li2026locusgs}, and WorldMirror~2.0~\cite{team2026hy}, Bottom: paired inputs and CoReSplat reconstructions of a bedroom, garden, lounge, and object exhibit using 2, 4, 12, and 4 input views, respectively.}
  \label{fig:teaser}
\end{minipage}
\par\vspace{8pt}

}

\begin{document}
\setcounter{footnote}{1}
\maketitle

\begin{abstract}
Query-based feed-forward 3D Gaussian reconstruction enables flexible primitive placement with a fixed query budget.
Its effectiveness depends on allocating these queries to cover image observations and aggregating multi-view evidence through appropriate geometric relationships.
We present \textbf{CoReSplat}, a Coverage-Aware Scaffold Refinement framework with two complementary designs.
\textbf{Angular Coverage Sampling (ACS)} constructs a depth-derived scaffold by prioritizing large angular gaps across input views, promoting more even image-space coverage.
\textbf{Scene--Ray Geometric Attention (SRGA)} uses Scene--Ray RoPE to encode relative scene layout through global positions in self-attention and query--image correspondence through camera-local directions in cross-attention, complemented by an angular bias.
Queries refine Gaussian positions through 3D offsets scaled by local scaffold spacing, and the predicted centers update spatial references for appearance retrieval.
This couples geometric refinement with evidence aggregation while maintaining a fixed primitive budget.
On DL3DV-Benchmark, CoReSplat achieves the lowest LPIPS among evaluated methods in both pose-conditioned and pose-free settings with 2, 4, and 12 input views.
In the pose-conditioned setting, it leads all three metrics at every input-view count and improves PSNR by \textbf{1.19--1.72 dB} over the strongest baseline.
\end{abstract}

\section{Introduction}
\label{sec:intro}

\begin{figure*}[t]
  \centering
  \captionsetup[subfigure]{font=small}
  \begin{subfigure}[t]{0.594\textwidth}
    \centering
    \includegraphics[width=\linewidth]{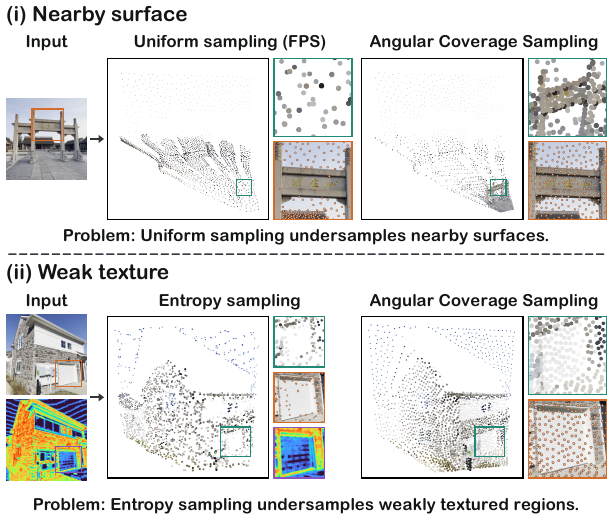}
    \caption{Query allocation}
    \label{fig:intro_sampling}
  \end{subfigure}\hfill
  \begin{subfigure}[t]{0.404\textwidth}
    \centering
    \includegraphics[width=\linewidth]{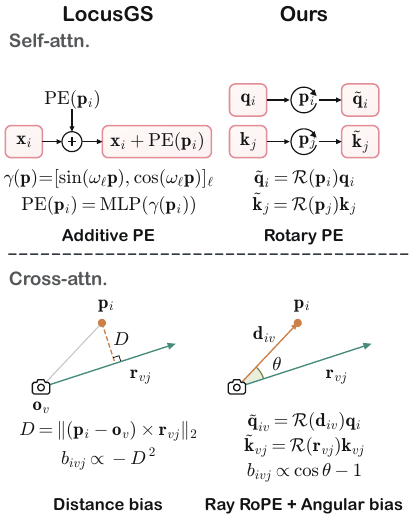}
    \caption{Geometric attention}
    \label{fig:intro_srga}
  \end{subfigure}
  \par\vspace{-5pt}
  \caption{\textbf{Query allocation and geometric attention.}
  (a) Uniform spatial sampling undersamples nearby surfaces, while entropy-guided sampling undersamples weakly textured regions. Angular Coverage Sampling (ACS) guides query allocation through angular coverage.
  (b) LocusGS~\cite{li2026locusgs} uses a distance bias for cross-attention and additive positional encoding for self-attention. Our Scene--Ray Geometric Attention (SRGA) combines ray-direction RoPE with an angular bias for cross-attention and uses 3D position RoPE for self-attention.}
  \label{fig:intro_comparison}
  \par\vspace{-6pt}
\end{figure*}

Feed-forward 3D Gaussian Splatting (3DGS)~\cite{kerbl20233d} enables efficient reconstruction of 3D scenes from sparse multi-view images~\cite{zhang2025flare,jiang2025anysplat,lin2025depth,team2026hy,hu2026infinisplat}.
Early \emph{pixel-aligned methods}~\cite{charatan2024pixelsplat,chen2024mvsplat,liu2024mvsgaussian,zhang2024gs,xu2025depthsplat} predict Gaussians along camera rays, providing direct geometric correspondence with image observations, yet restricting primitive placement to image grids.
Recent \emph{query-based methods}~\cite{an2025c3g,ren2026tokengs,itkin2026globalsplat,li2026querysplat} instead decode Gaussians from a fixed set of learnable tokens, enabling flexible 3D placement and reducing redundancy across overlapping views.
This flexibility, however, raises a fundamental challenge: \emph{how can a limited number of 3D queries be effectively allocated and guided by multi-view observations?}

\textbf{Query allocation} can be formulated as selecting 3D anchors that provide spatial references, with related feed-forward methods~\cite{zhang2026anchorsplat,zhang2026sparsesplat,ye2026anchor3dgs} guiding anchor sampling by Euclidean spacing or local image entropy.
These criteria can leave large image regions underrepresented: uniform spatial spacing may undersample nearby surfaces, while entropy-guided sampling may do so when these surfaces are weakly textured. (Figure~\ref{fig:intro_comparison}\subref{fig:intro_sampling}).
This motivates allocating a fixed query budget using multi-view projection geometry to promote more even \emph{image-space coverage}.

Once queries are anchored, \textbf{evidence aggregation} must account for their relationships with both other queries and image observations.
Query–query interactions depend on relative spatial layout, whereas query–image correspondence depends on the viewing geometry of each camera~\cite{li2026locusgs,xiong2023cape,miyato2024gta}.
This motivates a unified positional encoding design that adapts to these geometric roles, preserving scene-space relationships while expressing query–image correspondence through the viewing geometry of each input camera.

To address these challenges, we propose \textbf{CoReSplat}, an image-space \textbf{\underline{Co}verage-Aware Scaffold \underline{Re}finement} framework with two complementary designs (Figure~\ref{fig:pipeline}).
\textbf{(1) Angular Coverage Sampling (ACS)} constructs a sparse geometric scaffold from depth-derived candidates by prioritizing large angular gaps across input views.
This promotes a more even distribution of anchor projections in image space, helping allocate a fixed query budget to nearby and distant surfaces according to the image area they occupy.
\textbf{(2) Scene--Ray Geometric Attention (SRGA)} distinguishes spatial relationships within the scene from those between the scene and its image observations.
At its core, \textbf{Scene--Ray RoPE (SR-RoPE)} encodes global query positions for self-attention, while encoding query and ray directions in a shared camera-local frame for cross-attention, which is further guided by an angular bias (Figure~\ref{fig:intro_comparison}\subref{fig:intro_srga}).

To keep this geometric guidance aligned with the reconstructed scene, we update the spatial references used for appearance retrieval. Each query refines the depth-derived initialization through 3D offsets scaled by local scaffold spacing, adapting the refinement scale to the local anchor density. The predicted Gaussian centers then provide updated references for SRGA in the appearance stage.

Experiments on DL3DV-Benchmark demonstrate that CoReSplat achieves the \textbf{lowest LPIPS among the evaluated methods} in both pose-conditioned and pose-free settings with 2, 4, and 12 input views.
In the pose-conditioned setting, it leads all three metrics at every input-view count and improves PSNR by \textbf{1.19--1.72 dB} over the strongest baseline.
Figure~\ref{fig:teaser} compares reconstructed Gaussian scenes from a shared external viewpoint and presents CoReSplat reconstructions across diverse scenes and input-view counts.

Our main contributions are summarized as follows:
\begin{itemize}
    \item We propose \textbf{CoReSplat}, a query-based framework for feed-forward 3D Gaussian reconstruction through scaffold refinement. Its \textbf{Angular Coverage Sampling (ACS)} allocates a fixed query budget using multi-view angular gaps to improve image-space coverage.
    \item We develop \textbf{Scene--Ray Geometric Attention (SRGA)} with \textbf{Scene--Ray RoPE (SR-RoPE)} encoding global query positions and camera-local ray directions to guide scene interactions and image evidence retrieval.
    \item Experiments on DL3DV-Benchmark demonstrate state-of-the-art performance in pose-conditioned and pose-free settings, with ablations validating the effectiveness of query allocation, geometric attention, and scaffold refinement.
\end{itemize}

\section{Related Work}
\label{sec:related_work}

\subsection{Feed-Forward 3D Gaussian Reconstruction}
Feed-forward Gaussian reconstruction organizes primitives around pixels, voxels, or scene queries.
Pixel-aligned methods place Gaussians along camera rays using image features and estimated geometry~\cite{charatan2024pixelsplat,chen2024mvsplat,liu2024mvsgaussian,zhang2024gs,xu2025depthsplat,szymanowicz2024splatter,tang2025hisplat,ziwen2025long}, while voxel-aligned methods use shared 3D grids~\cite{wang2026volsplat}.
Query-based methods decode Gaussians from scene tokens that aggregate multi-view evidence, enabling primitive placement independently of image grids~\cite{an2025c3g,ren2026tokengs,itkin2026globalsplat}.
QuerySplat~\cite{li2026querysplat} separates geometry prediction from appearance decoding, using geometry features to condition subsequent appearance retrieval.
Unposed reconstruction combines camera estimation and learned geometry~\cite{smart2024splatt3r,ye2025no,kang2025selfsplat,zhang2025flare,jiang2025anysplat,chen2024pref3r}.
Foundation models provide geometric priors through predicted pointmaps, depths, and cameras from input images~\cite{wang2024dust3r,wang2025vggt,lin2025depth}.

\subsection{Query Allocation and Scaffold Refinement}
Anchor-based representations group Gaussians around spatial references and adapt coverage through anchor growing and pruning during per-scene optimization~\cite{lu2024scaffold}.
Feed-forward allocation samples depth-derived surfaces by surface area or spatial spacing~\cite{wang2026infinisplat,zhang2026anchorsplat}, combines surface samples with queries throughout 3D space~\cite{peng2026uniquer}, or prioritizes image entropy~\cite{zhang2026sparsesplat,ye2026anchor3dgs}.
During decoding, uncertainty-guided token expansion introduces additional tokens to adapt reconstruction capacity~\cite{cho2026atsplat}.
LocusGS~\cite{li2026locusgs} progressively updates anchor centers and support radii across decoder layers to guide query interactions, feature aggregation, and Gaussian generation for scene reconstruction.

\subsection{Geometric Attention and Positional Encoding}
Geometric attention uses coordinate embeddings, attention biases, and relative feature transformations.
Global and camera-local coordinates provide positional information for multi-view aggregation~\cite{liu2022petr,xiong2023cape}; coordinate and ray embeddings also guide Gaussian query decoding~\cite{peng2026uniquer,ye2026anchor3dgs}.
LocusGS~\cite{li2026locusgs} uses an anchor-to-ray bias to favor relevant image observations across input views.

Rotary encodings express relative positions through feature rotations, with extensions to image grids~\cite{su2024roformer,heo2024rotary}.
Camera-conditioned transformations encode relative poses and projective relationships~\cite{kong2024eschernet,miyato2024gta,li2026cameras}.
Recent rotary encodings represent image tokens through predicted positions along viewing rays in the query camera's frame and account for depth uncertainty through expected rotary transformations~\cite{wu2026rayrope}.
Volumetric representations capture alternative depth hypotheses and patch extent, with rotary encodings integrated over their projected distributions~\cite{kim2026worldrope}.

\section{Method}
\label{sec:method}

\begin{figure*}[t]
  \centering
  \includegraphics[width=\textwidth]{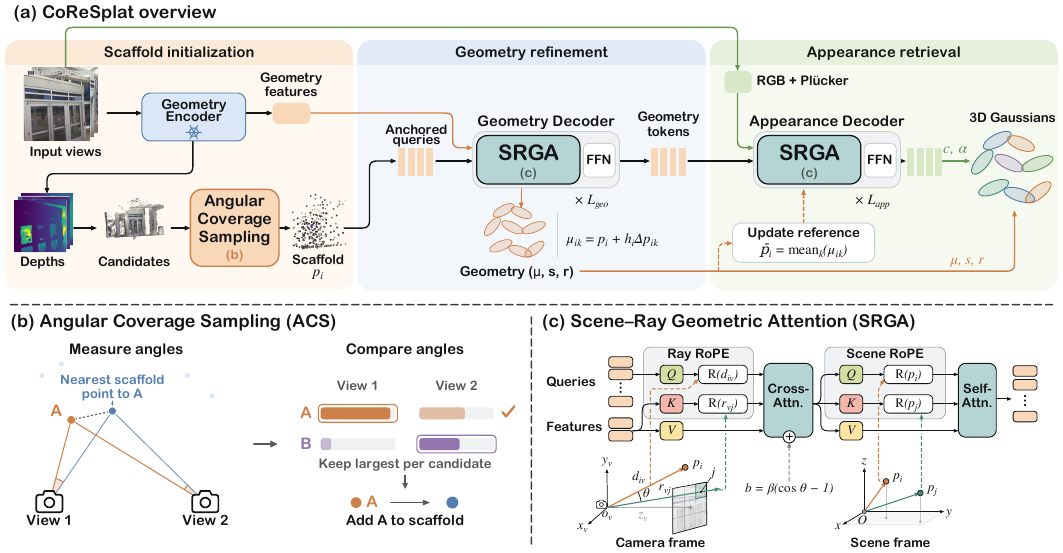}
  \par\vspace{-5pt}
  \caption{\textbf{Overview of CoReSplat.}
  A frozen geometric backbone predicts depth and image features. Angular Coverage Sampling selects the initial scaffold from the back-projected candidate cloud. Geometry queries refine Gaussian centers, scales, and rotations; appearance queries then retrieve evidence at the updated spatial references and predict colors and opacities. Both stages use SRGA: SR-RoPE encodes global positions for self-attention and camera-local ray directions for cross-attention, complemented by an angular compatibility bias.}
  \label{fig:pipeline}
  \par\vspace{-6pt}
\end{figure*}

Given a set of $V$ input images $\mathcal I=\{I_v\}_{v=1}^{V}$, CoReSplat predicts a 3D Gaussian scene in a single forward pass (Figure~\ref{fig:pipeline}).
We represent the scene with $N$ query tokens, each associated with a scaffold position $\mathbf p_i$ ($i=1,\ldots,N$) and decoded into $K$ Gaussians, keeping the primitive budget $NK$ fixed across input-view counts.
For input view $v$, the intrinsic matrix $K_v$, world-to-camera rotation $R_v$, and translation $t_v$ define the projection geometry for that view.

To initialize these queries, Angular Coverage Sampling (ACS) selects scaffold positions from depths predicted by a frozen geometric backbone~\cite{wang2026vggt}, according to angular gaps across input views (Section~\ref{sec:method_sampling}).
Anchored at these positions, the queries aggregate geometry-aware features through Scene--Ray Geometric Attention (SRGA), which models spatial relationships among queries and directional relationships with image tokens (Section~\ref{sec:method_srga}).
Following QuerySplat~\cite{li2026querysplat}, we decouple geometry and appearance decoding, yet we additionally predict scaffold-relative 3D offsets and use mean Gaussian centers as refined query references for appearance retrieval. (Section~\ref{sec:method_refinement}).
During training, we render the predicted Gaussian scene from the input views and held-out target viewpoints, and optimize the reconstruction with depth-consistent supervision (Section~\ref{sec:method_training}).

\subsection{Angular Coverage Sampling}
\label{sec:method_sampling}

ACS allocates a fixed query budget by selecting anchors from depth-derived candidates, using multi-view angular separation to promote image-space coverage.

\noindent\textbf{Candidate point construction.}
We construct a shared candidate set $\mathcal P$ by back-projecting the predicted depth map $D_v$ of each input view $v$.
For image coordinate $\mathbf u$, let $\tilde{\mathbf u}$ denote its homogeneous form.
The corresponding scene point is
\begin{equation}
    \mathbf x
    =
    R_v^\top
    \left(D_v(\mathbf u)K_v^{-1}\tilde{\mathbf u}-t_v\right).
    \label{eq:method_backprojection}
\end{equation}
Candidates are sampled on a coarse image grid, excluding invalid depths and large local depth discontinuities.

\noindent\textbf{Scaffold sampling.}
Starting from one randomly selected candidate, we progressively expand the scaffold set $\mathcal S\subseteq\mathcal P$.
For each remaining candidate $\mathbf x$, we identify its nearest selected anchor in 3D:
\begin{equation}
    \mathbf n_{\mathcal S}(\mathbf x)
    =
    \underset{\mathbf p\in\mathcal S}{\arg\min}
    \|\mathbf x-\mathbf p\|_2.
    \label{eq:method_nearest_scaffold}
\end{equation}
This anchor provides a local spatial reference whose angular separation from the candidate is evaluated across input cameras.
Let $\mathbf o_v=-R_v^\top t_v$ denote camera $v$'s center and $\mathbf r_v(\mathbf x)=(\mathbf x-\mathbf o_v)/\|\mathbf x-\mathbf o_v\|_2$ the unit viewing direction.
We define the sampling score as
\begin{equation}
    w(\mathbf x;\mathcal S)
    =
    \max_v
    \arccos\!\left(
    \mathbf r_v(\mathbf x)^\top
    \mathbf r_v\bigl(\mathbf n_{\mathcal S}(\mathbf x)\bigr)
    \right).
    \label{eq:method_sampling_weight}
\end{equation}
Angular separation serves as a geometric proxy for local projected spacing.
Taking the maximum prioritizes intervals with a large angular extent from any input camera.

We select $\mathbf p_{\mathrm{next}}=\arg\max_{\mathbf x\in\mathcal P\setminus\mathcal S}w(\mathbf x;\mathcal S)$, insert it into $\mathcal S$, and update the nearest-anchor assignments and affected scores.
Repeating this process yields $N$ scaffold positions $\{\mathbf p_i\}_{i=1}^{N}$, each associated with a learnable query and used as its spatial reference for geometric attention and subsequent Gaussian refinement in the decoder.

\subsection{Scene--Ray Geometric Attention}
\label{sec:method_srga}

SRGA uses \textbf{Scene--Ray RoPE (SR-RoPE)} to encode scene positions for query--query interactions and camera-local directions for query--image interactions.
Both use the same rotary operator, with an additional angular bias guiding image evidence retrieval.
Following RoPE~\cite{su2024roformer}, let $\mathcal R(\mathbf z)$ rotate feature-channel pairs using the three components of $\mathbf z$, each assigned to a separate group of channels at multiple frequencies for spatial encoding.

\noindent\textbf{Global-frame self-attention.}
For an attention head of dimension $d$, let $\mathbf q_i,\mathbf k_j\in\mathbb R^d$ denote the query and key features of scene tokens $i,j$~\cite{vaswani2017attention}.
We encode their scene positions through
\begin{equation}
    s^{\mathrm{self}}_{ij}
    =
    \frac{
    \bigl(\mathcal R(\mathbf p_i)\mathbf q_i\bigr)^\top
    \bigl(\mathcal R(\mathbf p_j)\mathbf k_j\bigr)
    }{\sqrt d}.
    \label{eq:method_self_attention}
\end{equation}
The relative rotary phases depend on $\mathbf p_j-\mathbf p_i$, making feature interactions sensitive to the queries' relative 3D layout.

\noindent\textbf{Camera-frame cross-attention.}
For image token $j$ in view $v$, let $\mathbf u_{vj}$ denote its patch center and $\tilde{\mathbf u}_{vj}$ its homogeneous coordinate.
We express the query's viewing direction and the patch ray in camera $v$'s local frame:
\begin{equation}
    \mathbf d_{iv}=\frac{R_v\mathbf p_i+t_v}{\|R_v\mathbf p_i+t_v\|_2},
    \quad
    \mathbf r_{vj}=\frac{K_v^{-1}\tilde{\mathbf u}_{vj}}{\|K_v^{-1}\tilde{\mathbf u}_{vj}\|_2}.
    \label{eq:method_camera_rays}
\end{equation}
These unit directions describe projection geometry independently of radial distance; matching directions correspond to the query projecting at the patch center.
The same query feature is encoded separately for each camera.
With image-key feature $\mathbf k_{vj}\in\mathbb R^d$, the cross-attention score is
\begin{equation}
    \begin{aligned}
        s^{\mathrm{cross}}_{i,vj}
        &=
        \frac{
        \bigl(\mathcal R(\mathbf d_{iv})\mathbf q_i\bigr)^\top
        \bigl(\mathcal R(\mathbf r_{vj})\mathbf k_{vj}\bigr)
        }{\sqrt d}\\
        &\quad -
        \frac{\beta}{2}
        \|\mathbf d_{iv}-\mathbf r_{vj}\|_2^2.
    \end{aligned}
    \label{eq:method_cross_attention}
\end{equation}
The rotary term conditions feature matching on differences between the direction vectors.
The angular bias, with fixed strength $\beta=2$, adds a smooth penalty that increases with their angular separation.
Scores are normalized jointly across all input views to aggregate image evidence.

Both geometry and appearance decoders use SRGA.
Geometry decoding uses the scaffold positions $\mathbf p_i$, while appearance decoding uses the updated spatial references defined in Section~\ref{sec:method_refinement}.
Further implementation details for both decoders are provided in the appendix.

\subsection{Scaffold Refinement and Appearance Retrieval}
\label{sec:method_refinement}

\noindent\textbf{Geometry refinement.}
Each geometry token $i$ predicts offsets, scales, and rotations for $K$ Gaussians~\cite{kerbl20233d}.
For its $k$-th Gaussian, let $\Delta\mathbf p_{ik}\in\mathbb R^3$ denote the predicted offset and $\boldsymbol\mu_{ik}$ the resulting center.
We scale positional offsets by the local scaffold spacing $h_i$, defined as the distance to the nearest other anchor:
\begin{equation}
    h_i=\min_{j\ne i}\|\mathbf p_i-\mathbf p_j\|_2,
    \quad
    \boldsymbol\mu_{ik}=\mathbf p_i+h_i\Delta\mathbf p_{ik}.
    \label{eq:method_position_refinement}
\end{equation}
This parameterization expresses 3D offsets in local spacing units, giving dense scaffold regions smaller displacement units and sparse regions larger ones.
Each Gaussian is displaced from its associated anchor in all three coordinates.
Gaussian scales use a capped exponential activation, and rotations are represented by normalized quaternions.

\noindent\textbf{Appearance retrieval.}
Each appearance token retrieves image evidence for the $K$ Gaussians associated with its query.
To align retrieval with the predicted geometry, we use their mean center as the token's updated spatial reference:
\begin{equation}
    \bar{\mathbf p}_i
    =
    \frac{1}{K}\sum_{k=1}^{K}\boldsymbol\mu_{ik}.
    \label{eq:method_appearance_reference}
\end{equation}
This summarizes the predicted Gaussian group with a single reference per query, retaining $N$ tokens for appearance decoding of Gaussian attributes.

We add learnable appearance embeddings to the geometry tokens and pass them to the appearance decoder.
SRGA uses $\bar{\mathbf p}_i$ for scene-space self-attention and recomputes the camera-local query directions for cross-attention.
Thus, both the geometry features and the updated spatial references guide appearance retrieval.
Each resulting token predicts separate RGB colors and opacities for its $K$ Gaussians.
Further details of the attribute activations for Gaussian prediction are provided in the appendix.

\subsection{Training Objective}
\label{sec:method_training}

\noindent\textbf{Rendering supervision.}
With the geometric backbone frozen, we jointly train the geometry and appearance decoders through differentiable rendering~\cite{mildenhall2021nerf} at input and held-out target viewpoints.
Training uses ground-truth poses and intrinsics for scaffold construction and rendering.
We match camera-translation scale to the predicted geometry using input-camera correspondences, preserving the ground-truth rotations and coordinate frame.

\noindent\textbf{Depth-consistent supervision masks.}
Following depth-consistent input support~\cite{hu2026infinisplat}, we construct binary masks $M_t$ to select RGB supervision pixels supported by input observations.
A separate frozen pass over input and supervision images predicts depths and cameras, which are aligned to the reconstruction frame.
Depth consistency is evaluated by back-projecting a supervision pixel and comparing its projected depth against the depth map of an input view from this joint pass.
Agreement within a tolerance in at least one input view provides geometric support.
Reconstruction features and scaffold candidates are derived from input images.

\noindent\textbf{Training losses.}
Let $t$ index input and target supervision views, with reference image $I_t$ and rendered image $\hat I_t$.
The RGB loss averages the $\ell_1$ error over valid pixels:
\begin{equation}
    \mathcal L_{\mathrm{rgb}}
    =
    \frac{
    \sum_{t,\mathbf u}
    M_t(\mathbf u)
    \|\hat I_t(\mathbf u)-I_t(\mathbf u)\|_1
    }{
    3\max\!\left(1,\sum_{t,\mathbf u}M_t(\mathbf u)\right)
    }.
    \label{eq:method_rgb_loss}
\end{equation}
We compute the structural loss $\mathcal L_{\mathrm{ssim}}=(1-\mathrm{SSIM})/2$~\cite{wang2004image} and perceptual loss $\mathcal L_{\mathrm{lpips}}$~\cite{zhang2018unreasonable} on complete images whose valid-pixel fraction exceeds $80\%$.
Following TokenGS~\cite{ren2026tokengs}, the visibility regularizer $\mathcal L_{\mathrm{vis}}$ penalizes Gaussian centers outside all supervision frusta, including their near and far clipping planes, encouraging the refined geometry to remain within the supervised viewing region.
The complete weighted training objective is given by
\begin{equation}
    \begin{aligned}
        \mathcal L
        &=
        \lambda_{\mathrm{rgb}}\mathcal L_{\mathrm{rgb}}
        +
        \lambda_{\mathrm{ssim}}\mathcal L_{\mathrm{ssim}}\\
        &\quad +
        \lambda_{\mathrm{lpips}}\mathcal L_{\mathrm{lpips}}
        +
        \lambda_{\mathrm{vis}}\mathcal L_{\mathrm{vis}}.
    \end{aligned}
    \label{eq:method_total_loss}
\end{equation}
Further details of mask construction, sky support, and loss computation are provided in the appendix.

\section{Experiments}
\label{sec:experiments}

\begin{table*}[t]
  \centering
  \setlength{\fboxsep}{1pt}
  \caption{\textbf{Novel-view synthesis on DL3DV-Benchmark.}
  Each view count uses eight context sets per scene and eight targets per set.
  \mbox{\colorbox{rankfirst}{First}, \colorbox{ranksecond}{second}, and \colorbox{rankthird}{third}}
  are ranked within each camera setting; the best is bold.}
  \label{tab:main_results}
  \vspace{-6pt}
  \begingroup
  \small
  \setlength{\tabcolsep}{1.5pt}
  \renewcommand{\arraystretch}{1.0}
  \newcommand{\mainmethod}[2]{%
    \mbox{#1~{\color{black!55}[#2]}}}
  \setlength{\aboverulesep}{0.3ex}
  \setlength{\belowrulesep}{0.3ex}
  \begin{tabularx}{\textwidth}{@{}lc>{\centering\arraybackslash}p{1.4cm}*{9}{>{\centering\arraybackslash}X}}
    \toprule
    \multirow{2}{*}[-0.3ex]{Method} & \multirow{2}{*}[-0.5ex]{\shortstack{Pose-\\free}} & \multirow{2}{*}[-0.5ex]{\makebox[1.4cm][c]{\shortstack{Gaussian\\Position}}} & \multicolumn{3}{c}{2 views}
           & \multicolumn{3}{c}{4 views}
           & \multicolumn{3}{c}{12 views} \\
    \cmidrule(lr){4-6}\cmidrule(lr){7-9}\cmidrule(lr){10-12}
    & & & PSNR$\uparrow$ & SSIM$\uparrow$ & LPIPS$\downarrow$
    & PSNR$\uparrow$ & SSIM$\uparrow$ & LPIPS$\downarrow$
    & PSNR$\uparrow$ & SSIM$\uparrow$ & LPIPS$\downarrow$ \\
    \midrule
    \mainmethod{AnySplat~\cite{jiang2025anysplat}}{SIGGRAPH Asia25} & $\checkmark$ & ray depth & 15.85 & 0.4323 & 0.4571 & 15.83 & 0.4398 & 0.4735 & 15.89 & 0.4589 & 0.4863 \\
    \mainmethod{WorldMirror 2.0~\cite{team2026hy}}{arXiv26.04} & $\checkmark$ & ray depth & 17.76 & 0.5588 & 0.3643 & 17.74 & 0.5669 & \rankthird{0.3818} & \rankthird{17.63} & 0.5687 & \ranksecond{0.3993} \\
    \mainmethod{InfiniSplat v2~\cite{hu2026infinisplat}}{arXiv26.10} & $\checkmark$ & ray depth & \rankthird{18.26} & \rankthird{0.6042} & \rankthird{0.3613} & \rankthird{17.92} & \rankthird{0.5982} & 0.3819 & 17.53 & \rankthird{0.5871} & \rankthird{0.4059} \\
    \mainmethod{QuerySplat~\cite{li2026querysplat}}{arXiv26.08} & $\checkmark$ & 3D global & \rankfirst{20.51} & \ranksecond{0.6484} & \ranksecond{0.3502} & \ranksecond{20.25} & \ranksecond{0.6486} & \ranksecond{0.3745} & \ranksecond{19.56} & \ranksecond{0.6280} & 0.4129 \\
    CoReSplat (ours) & $\checkmark$ & 3D offset & \ranksecond{20.46} & \rankfirst{0.6512} & \rankfirst{0.3000} & \rankfirst{20.51} & \rankfirst{0.6666} & \rankfirst{0.3179} & \rankfirst{20.29} & \rankfirst{0.6670} & \rankfirst{0.3434} \\
    \midrule
    \mainmethod{DepthSplat~\cite{xu2025depthsplat}}{CVPR25} & $\times$ & ray depth & 18.72 & 0.6301 & \rankthird{0.3513} & 18.54 & 0.6284 & \rankthird{0.3692} & 17.40 & 0.5844 & 0.4302 \\
    \mainmethod{WorldMirror 2.0~\cite{team2026hy}}{arXiv26.04} & $\times$ & ray depth & 18.62 & \rankthird{0.6458} & \ranksecond{0.3345} & 18.50 & \rankthird{0.6388} & \ranksecond{0.3550} & 18.32 & \rankthird{0.6308} & \ranksecond{0.3729} \\
    \mainmethod{InfiniSplat v2~\cite{hu2026infinisplat}}{arXiv26.10} & $\times$ & ray depth & 18.53 & 0.6311 & 0.3531 & 18.18 & 0.6229 & 0.3732 & 17.75 & 0.6089 & \rankthird{0.3983} \\
    \mainmethod{TokenGS~\cite{ren2026tokengs}}{CVPR26 highlight} & $\times$ & 3D global & \rankthird{19.91} & 0.6390 & 0.4401 & \rankthird{19.62} & 0.6289 & 0.4548 & \rankthird{18.81} & 0.6004 & 0.4929 \\
    \mainmethod{LocusGS~\cite{li2026locusgs}}{arXiv26.08} & $\times$ & 3D offset & \ranksecond{20.31} & \ranksecond{0.6568} & 0.4220 & \ranksecond{20.40} & \ranksecond{0.6636} & 0.4175 & \ranksecond{19.64} & \ranksecond{0.6384} & 0.4513 \\
    CoReSplat (ours) & $\times$ & 3D offset & \rankfirst{22.03} & \rankfirst{0.7456} & \rankfirst{0.2725} & \rankfirst{21.59} & \rankfirst{0.7294} & \rankfirst{0.3002} & \rankfirst{21.00} & \rankfirst{0.7069} & \rankfirst{0.3317} \\
    \bottomrule
  \end{tabularx}
  \endgroup
  \par\vspace{-6pt}
\end{table*}

\subsection{Experimental Setup}
\label{sec:experimental_setup}

\noindent\textbf{Dataset and evaluation protocol.}
We train on DL3DV with the 140 benchmark scenes held out and evaluate at $512\times512$ resolution~\cite{ling2024dl3dv}.
We compare pretrained pixel-aligned and query-based baselines (Table~\ref{tab:main_results}).
For each input-view count (2, 4, or 12), we sample eight context sets per scene. All methods use the same 1,120 sets and eight held-out targets per set, covering interpolation and extrapolation.
PSNR, SSIM~\cite{wang2004image}, and LPIPS~\cite{zhang2018unreasonable} are computed on full target images and averaged over the 8,960 target images for each input-view count.

\noindent\textbf{Camera settings.}
Pose-conditioned evaluation uses ground-truth input and target cameras; pose-free evaluation uses predicted cameras.
For pose-free CoReSplat, a separate pass over context and target images estimates evaluation cameras, aligned to the reconstruction frame by $\mathrm{Sim}(3)$ using the shared input cameras.
Both modes share the same trained weights and reconstruct scenes from context images in a single feed-forward reconstruction pass.

\noindent\textbf{Training details.}
The VGGT-$\Omega$ backbone~\cite{wang2026vggt} remains frozen during training.
The model uses $N=8192$ queries and $K=64$ Gaussians per query, fixing the output at 524,288 primitives across view counts.
We train with 2--12 context views for 400,000 steps at effective batch size two, using AdamW~\cite{loshchilov2018decoupled}, a peak learning rate of $10^{-4}$, 4,000 warm-up steps, and cosine decay.
The loss weights in Equation~\ref{eq:method_total_loss} are $(\lambda_{\mathrm{rgb}},\lambda_{\mathrm{ssim}},\lambda_{\mathrm{lpips}},\lambda_{\mathrm{vis}})=(1,0.2,0.05,1)$.
The appendix provides sampling, architecture, and optimization details and discusses inference speed and computational cost during scene reconstruction.

\subsection{Novel-View Synthesis}
\label{sec:comparison}

\begin{figure*}[t]
  \centering
  \begin{minipage}{\textwidth}
    \centering
    \includegraphics[width=\linewidth]{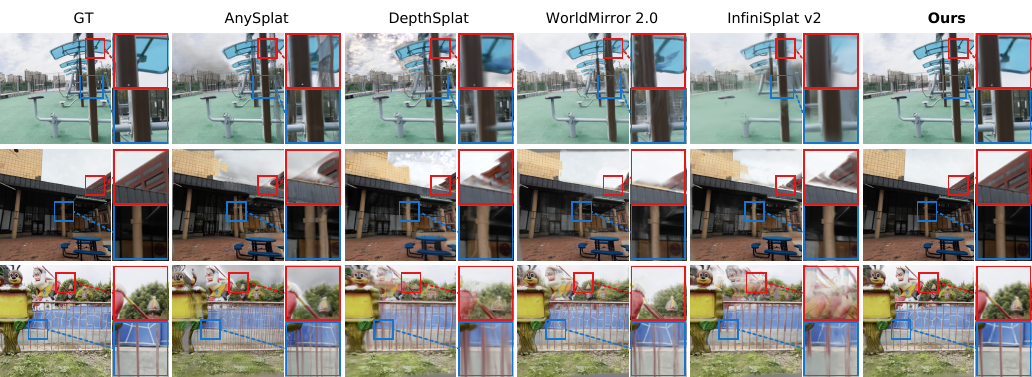}
    \par\vspace{-5pt}
    \caption{\textbf{Qualitative comparison on DL3DV-Benchmark with pixel-aligned methods.}
    Rows use 2, 4, and 12 context views from top to bottom.
    The first row shows an input view and the next two show held-out views.
    Red and blue boxes mark the two regions enlarged in each column.
    AnySplat uses predicted cameras. All other methods shown use ground-truth cameras.}
    \label{fig:qualitative_pixel_aligned}
  \end{minipage}
  \par\vspace{-6pt}
\end{figure*}

\begin{figure*}[t]
  \centering
  \begin{minipage}{\textwidth}
    \centering
    \includegraphics[width=\linewidth]{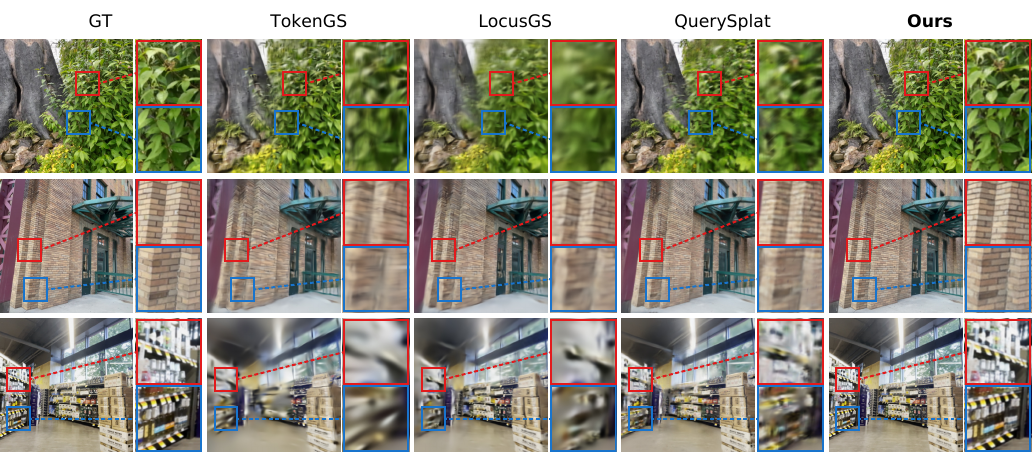}
    \par\vspace{-5pt}
    \caption{\textbf{Qualitative comparison on DL3DV-Benchmark with query-based methods.}
    Rows use 2, 4, and 12 context views from top to bottom.
    The first and third rows show input views and the middle row shows a held-out view.
    Red and blue boxes mark the two regions enlarged in each column.
    QuerySplat uses predicted cameras. CoReSplat, TokenGS, and LocusGS use ground-truth cameras.}
    \label{fig:qualitative_query_based}
  \end{minipage}
  \par\vspace{-6pt}
\end{figure*}

\noindent\textbf{Pose-conditioned reconstruction.}
Table~\ref{tab:main_results} shows that CoReSplat achieves the best PSNR, SSIM, and LPIPS among the evaluated pose-conditioned methods with 2, 4, and 12 input views.
PSNR improves by 1.19--1.72 dB over LocusGS, the strongest PSNR baseline. LPIPS decreases by 11.1\%--18.5\% relative to WorldMirror 2.0, the strongest perceptual baseline in this comparison.

\noindent\textbf{Pose-free reconstruction.}
CoReSplat achieves the best LPIPS at all three view counts, reducing it by 14.4\%--16.8\% relative to QuerySplat.
It also leads SSIM at all three view counts and PSNR with 4 and 12 inputs; QuerySplat leads PSNR with 2 inputs.

\noindent\textbf{Qualitative comparison.}
In the held-out views, CoReSplat preserves the roofline and individual railing bars more clearly than the pixel-aligned baselines (Figure~\ref{fig:qualitative_pixel_aligned}).
Against query-based methods, CoReSplat resolves individual leaves in the two-view input reconstruction and brick joints in the four-view held-out rendering (Figure~\ref{fig:qualitative_query_based}).

\subsection{Ablations and Analysis}
\label{sec:ablations}
\label{sec:repair_analysis}

The three component ablations use 8192 queries, four context views, ground-truth cameras, 50,000 training steps, and batch size one.
They share the same initialization and the losses and optimizer settings in Section~\ref{sec:experimental_setup}, with 500 warm-up steps and one fixed context and target set per benchmark scene.

\begin{table}[t]
  \centering
  \caption{\textbf{Query allocation at a fixed budget.} Each strategy uses $N=8192$ queries; mixtures split the budget equally. Bold marks the best score.}
  \label{tab:ablation_sampling}
  \vspace{-6pt}
  \begingroup
  \small
  \setlength{\tabcolsep}{3pt}
  \renewcommand{\arraystretch}{1.12}
  \begin{tabular*}{\columnwidth}{@{\extracolsep{\fill}}lccc@{}}
    \toprule
    Sampling strategy & PSNR$\uparrow$ & SSIM$\uparrow$ & LPIPS$\downarrow$ \\
    \midrule
    Uniform spatial sampling & 18.97 & 0.6106 & 0.4672 \\
    Entropy sampling & 18.52 & 0.5890 & 0.5078 \\
    $\frac12$ Uniform + $\frac12$ Entropy & 18.89 & 0.6040 & 0.4797 \\
    \midrule
    Entropy-guided ACS & 20.27 & 0.6714 & 0.3851 \\
    $\frac12$ Uniform + $\frac12$ ACS & 20.32 & 0.6773 & 0.3743 \\
    \midrule
    ACS (ours) & \textbf{20.50} & \textbf{0.6875} & \textbf{0.3608} \\
    \bottomrule
  \end{tabular*}
  \endgroup
  \par\vspace{-6pt}
\end{table}

\begin{figure*}[t]
  \centering
  \includegraphics[width=\textwidth]{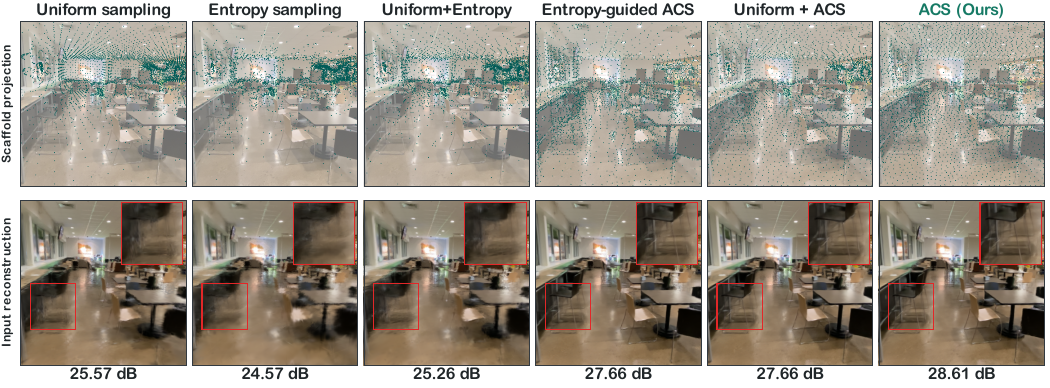}
  \par\vspace{-5pt}
  \caption{\textbf{Scaffold allocation and reconstruction quality.} Six strategies use the same four input views and $N=8192$ queries. Top: initial scaffold points projected onto the same input image, with identical point sizes. Bottom: the corresponding input-view Gaussian renderings; red squares mark a shared region magnified in the upper-right corner. Values below the images report input-view PSNR. ACS distributes queries across the floor and ceiling and preserves chair-leg structure. Table~\ref{tab:ablation_sampling} reports the aggregate held-out target-view results.}
  \label{fig:scaffold_sampling}
  \par\vspace{-6pt}
\end{figure*}

\noindent\textbf{Query allocation.}
Table~\ref{tab:ablation_sampling} compares ACS with uniform spatial sampling, entropy sampling, and their combinations at a fixed query budget.
ACS achieves the best scores, improving PSNR by 1.53\,dB and reducing LPIPS by 22.8\% over uniform spatial sampling.
Pure ACS also outperforms entropy-weighted ACS and equal-budget mixtures, supporting allocation driven by angular coverage.
Figure~\ref{fig:scaffold_sampling} connects this result to more even anchor projections across the floor and ceiling and clearer chair-leg reconstruction.

\begin{table}[t]
  \centering
  \caption{\textbf{Scene--ray geometric attention.} All variants use ACS.}
  \label{tab:ablation_position_encoding}
  \vspace{-6pt}
  \begingroup
  \small
  \setlength{\tabcolsep}{3pt}
  \renewcommand{\arraystretch}{1.12}
  \begin{tabular*}{\columnwidth}{@{\extracolsep{\fill}}lccc@{}}
    \toprule
    Variant & PSNR$\uparrow$ & SSIM$\uparrow$ & LPIPS$\downarrow$ \\
    \midrule
    Fourier+MLP~\cite{tancik2020fourier} & 18.82 & 0.6100 & 0.4618 \\
    w/o Ray RoPE & 18.89 & 0.6160 & 0.4569 \\
    w/o Angular bias & 20.45 & 0.6856 & 0.3632 \\
    SRGA (ours) & \textbf{20.50} & \textbf{0.6875} & \textbf{0.3608} \\
    \bottomrule
  \end{tabular*}
  \endgroup
  \par\vspace{-6pt}
\end{table}

\noindent\textbf{Scene--ray evidence aggregation.}
Table~\ref{tab:ablation_position_encoding} isolates Ray RoPE and the angular bias while retaining ACS and global self-attention RoPE.
Ray RoPE improves PSNR by 1.61\,dB and reduces LPIPS by 21.0\% relative to the variant without Ray RoPE, showing the contribution of direction-conditioned feature matching.
The angular bias provides a further 0.06\,dB PSNR gain and reduces LPIPS by 0.7\% relative to the variant without the bias.
A separate Fourier+MLP control~\cite{tancik2020fourier} replaces both rotary encodings with additive position embeddings while retaining the bias; full SRGA improves PSNR by 1.68\,dB and reduces LPIPS by 21.9\% relative to this control.

\begin{table}[t]
  \centering
  \caption{\textbf{Absolute versus relative positional offsets.} A fixed coefficient $c=0.01$ expresses offsets in scene units, whereas $h_i$ adapts them to the local scaffold spacing. Both variants refine the same initial scaffold anchors.}
  \label{tab:ablation_offsets}
  \vspace{-6pt}
  \begingroup
  \small
  \setlength{\tabcolsep}{3pt}
  \renewcommand{\arraystretch}{1.12}
  \begin{tabular*}{\columnwidth}{@{\extracolsep{\fill}}lccc@{}}
    \toprule
    Offset parameterization & PSNR$\uparrow$ & SSIM$\uparrow$ & LPIPS$\downarrow$ \\
    \midrule
    Absolute: $\mathbf p_i+c\Delta\mathbf p_{ik}$ & 20.41 & 0.6848 & 0.3649 \\
    Relative: $\mathbf p_i+h_i\Delta\mathbf p_{ik}$ & \textbf{20.50} & \textbf{0.6875} & \textbf{0.3608} \\
    \bottomrule
  \end{tabular*}
  \endgroup
  \par\vspace{-6pt}
\end{table}

\noindent\textbf{Offset parameterization.}
Table~\ref{tab:ablation_offsets} varies the positional coefficient between a fixed $c=0.01$ and the local scaffold spacing $h_i$, keeping the anchors and remaining geometry decoding settings unchanged.
Spacing-relative offsets improve all three metrics, reducing LPIPS from 0.3649 to 0.3608 and supporting refinement in local spacing units.

\begin{figure}[!htbp]
  \centering
  \includegraphics[width=\columnwidth]{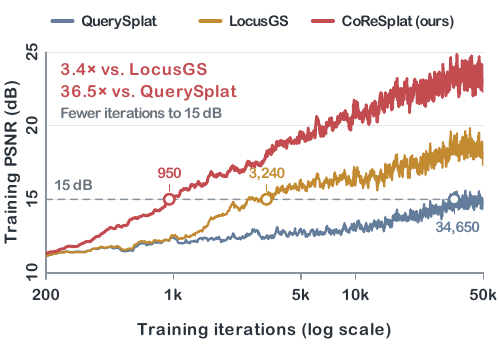}
  \par\vspace{-5pt}
  \caption{\textbf{Convergence speed.} Training PSNR on DL3DV 1K with identical smoothing and a logarithmic iteration axis shown from iteration 200. A sustained crossing requires smoothed PSNR to remain at or above 15\,dB for 200 consecutive iterations. CoReSplat reaches this threshold at iteration 950, versus 3,240 for LocusGS and 34,650 for QuerySplat.}
  \label{fig:convergence}
  \par\vspace{-6pt}
\end{figure}

\noindent\textbf{Convergence speed.}
Figure~\ref{fig:convergence} compares complete QuerySplat~\cite{li2026querysplat}, LocusGS~\cite{li2026locusgs}, and CoReSplat configurations on DL3DV 1K over 50,000 training steps, using four context views, 1024 queries, and 64 Gaussians per query.
QuerySplat, LocusGS, and CoReSplat train their reconstruction modules from scratch; each method retains its training objective.
To reach a sustained training PSNR of 15\,dB, LocusGS and QuerySplat require $3.4\times$ and $36.5\times$ as many iterations as CoReSplat, respectively.
CoReSplat also achieves the highest final training PSNR.
The appendix details the ablation implementations, training configurations, and curve processing for all methods.

\section{Conclusion}
\label{sec:conclusion}

CoReSplat combines angular query allocation, scene--ray attention, and spacing-relative scaffold refinement for feed-forward Gaussian reconstruction.
On DL3DV-Benchmark, it leads LPIPS in both camera settings and all three pose-conditioned metrics across 2, 4, and 12 views.

\vfill
\noindent\textbf{Limitations and discussion.}
Depth and camera errors, missing surfaces, fixed query capacity, and sequential sampling limit reconstruction quality, scalability, and speed.
Future work includes uncertainty- and occlusion-aware allocation, adaptive query budgets, and parallel sampling.

\section*{LLM Usage Statement}
OpenAI Codex was used as an assistive tool for manuscript writing and editing, figure and table preparation, code development, and experimental workflows. Its use in manuscript preparation also included proofreading, LaTeX editing, consistency checks, and preparation of the submission files.
The authors retain full responsibility for reviewing and verifying all tool-assisted content and for the accuracy and integrity of the research and the final manuscript.

{\small
  \bibliographystyle{ieeenat_fullname}
  \bibliography{main}
}

\appendix
\numberwithin{equation}{section}
\twocolumn[{\centering\Large\bfseries Appendix\par\vspace{1em}}]
\raggedbottom
\numberwithin{table}{section}

\section{Evaluation Protocol}
\label{sec:appendix}
\label{sec:appendix_evaluation}

\subsection{Evaluation Setup}

\noindent\textbf{Dataset and views.}
We evaluate on the 140 held-out scenes of DL3DV-Benchmark~\cite{ling2024dl3dv}
using $V \in \{2,4,12\}$ context views. For each scene and each $V$, we sample eight sets of $V$ context frames, each paired with eight held-out target frames.
All methods share the resulting 1,120 context sets per $V$.

We measure the angular span of a context set by summing the angles between
the camera optical axes of successive frames along the trajectory from the
first context frame to the last. We select context sets with angular spans in
$[20^\circ,40^\circ]$, $[30^\circ,60^\circ]$, and $[40^\circ,120^\circ]$
for $V=2$, $4$, and $12$, respectively. The corresponding angular extension
ranges beyond the context interval are $[10^\circ,20^\circ]$,
$[20^\circ,40^\circ]$, and $[30^\circ,60^\circ]$.

\noindent\textbf{Metric aggregation.}
For the main comparison, we evaluate each full target image at
$512 \times 512$ pixels after clamping RGB values to $[0,1]$. We compute
PSNR from the mean squared error over all pixels and RGB channels,
SSIM~\cite{wang2004image} with an $11 \times 11$ Gaussian window, and
LPIPS~\cite{zhang2018unreasonable} with features extracted by a VGG network.

Let $\mathcal{T}_{s,r,V}$ be the eight targets for context set $r$ in
scene $s$ at context size $V$. For a per-view score $m_{s,r,t,V}$,
the main table reports the mean over all 8,960 target renderings,
\begin{equation}
  \bar{m}_V = \frac{1}{140 \cdot 8 \cdot 8}
  \sum_{s=1}^{140} \sum_{r=1}^{8}
  \sum_{t\in\mathcal{T}_{s,r,V}} m_{s,r,t,V}.
  \label{eq:appendix_metric_average}
\end{equation}
For the view-type breakdown in Section~\ref{sec:appendix_results}, we pool
per-view scores across all sets and compute a separate mean for each view type.

\subsection{Camera Alignment}
\label{sec:appendix_cameras}

\noindent\textbf{Pose-free alignment.}
We first run the backbone on the context images to establish the reconstruction
coordinate frame. A second pass jointly predicts cameras for the context and
target images. To express these predictions in the reconstruction frame, we
estimate a similarity transform using only the camera poses predicted for the
same context views in both passes. This procedure requires no ground-truth poses.

For each context view $v \in \mathcal{C}$, let $Q_v$ and $\mathbf{o}_v$ denote
the camera-to-world rotation and camera center from the context-only pass, and
let $\widehat{Q}_v$ and $\widehat{\mathbf{o}}_v$ denote their counterparts from
the joint pass. We compute the alignment rotation $A$ by projecting
$\sum_{v \in \mathcal{C}} Q_v \widehat{Q}_v^\top$ onto $\mathrm{SO}(3)$ via
singular value decomposition. Let $\boldsymbol{\mu}$ and
$\widehat{\boldsymbol{\mu}}$ be the mean context camera centers from the
context-only and joint passes, respectively. The scale $s$ and translation
$\mathbf{b}$ are
\begin{equation}
  s =
  \left(
    \frac{\sum_{v \in \mathcal{C}}
          \lVert \mathbf{o}_v - \boldsymbol{\mu} \rVert_2^2}
         {\sum_{v \in \mathcal{C}}
          \lVert \widehat{\mathbf{o}}_v - \widehat{\boldsymbol{\mu}} \rVert_2^2}
  \right)^{1/2},
  \quad
  \mathbf{b} = \boldsymbol{\mu} - s A \widehat{\boldsymbol{\mu}}.
  \label{eq:appendix_sim3}
\end{equation}
For every context and target view $i$ in the joint pass, the aligned camera
has rotation $A\widehat{Q}_i$, center $s A \widehat{\mathbf{o}}_i + \mathbf{b}$,
and the intrinsics predicted by that pass.

\noindent\textbf{Pose-conditioned evaluation.}
We use ground-truth cameras for reconstruction from context views and for
rendering target views. To match the scale of the predicted geometry, we fit
an Umeyama similarity transform from the ground-truth context camera centers
to their counterparts predicted by VGGT-$\Omega$~\cite{wang2026vggt} in the
context-only pass. The fitted scale rescales all context and target camera
centers about the dataset origin. Both reconstruction and rendering use
the dataset camera rotations and intrinsics.

\section{Additional Results on DL3DV-Benchmark}
\label{sec:appendix_results}

\noindent\textbf{Full-image results by view type.}
Tables~\ref{tab:full_2}--\ref{tab:full_12} report context-view reconstruction
and target-view synthesis separately. Interpolation targets lie between the
first and last context frames in the sequence, while extrapolation targets
lie outside that interval. CoReSplat achieves the lowest LPIPS on both target
types across all context sizes in both camera settings. With ground-truth
cameras, it also achieves the highest PSNR and SSIM across all three context
sizes for both interpolation and extrapolation targets.

\noindent\textbf{Results with depth-consistent masks.}
Tables~\ref{tab:masked_2}--\ref{tab:masked_12} report target-view synthesis scores
using the depth-consistent masks from Section~\ref{sec:appendix_implementation}.
These masks identify target regions supported by the context views, allowing
us to assess rendering quality where the input images provide geometric
evidence. For each rendering and its reference image, we fill pixels outside the mask
with the same gray value and compute all three metrics on the resulting image
pair. Context-view scores use full images. Across all three context sizes,
CoReSplat retains the lowest LPIPS on both target types in both the
pose-conditioned and pose-free settings.

\begin{figure*}[p]
  \centering
  \includegraphics[width=\textwidth]{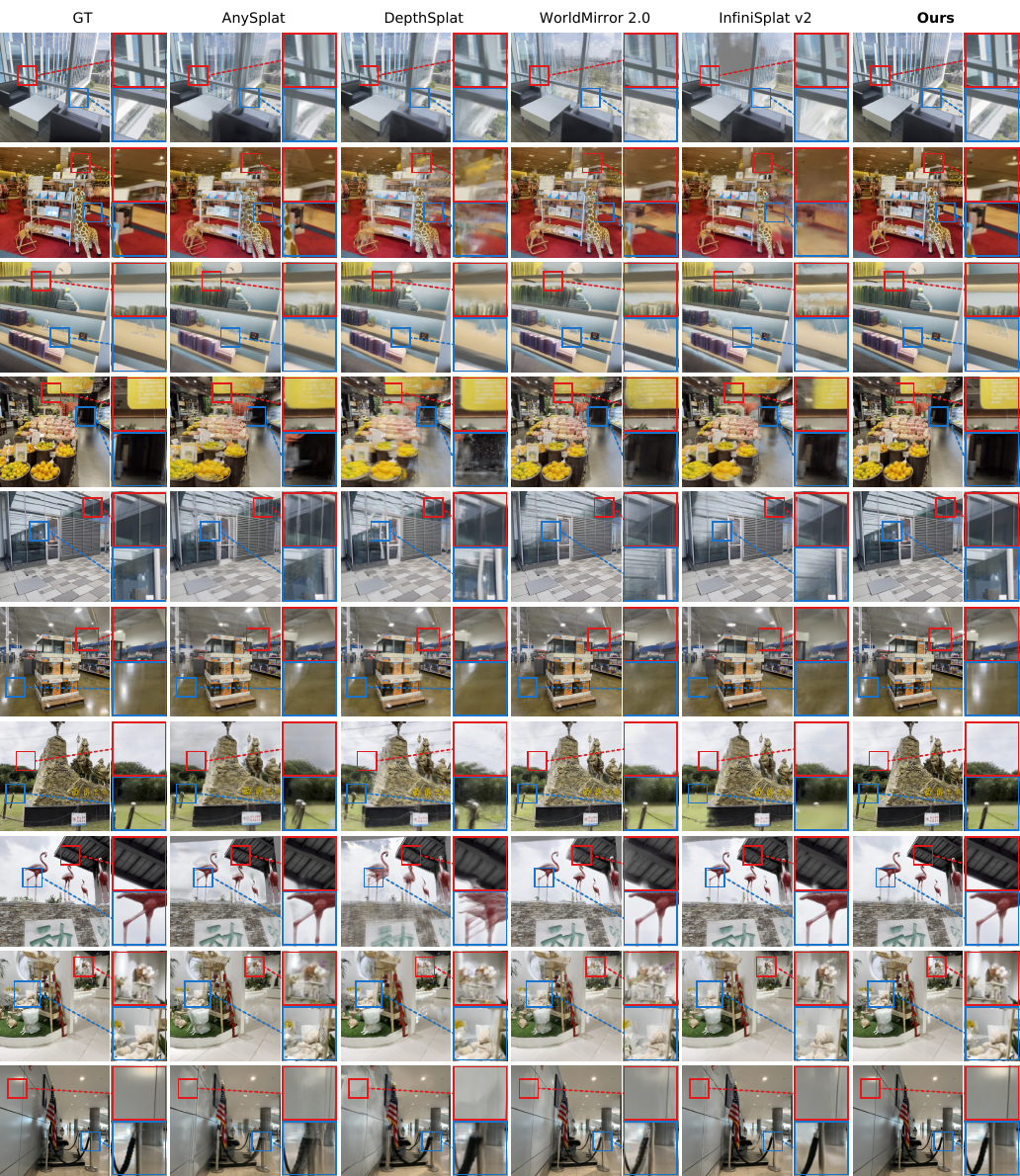}
  \caption{\textbf{Qualitative comparison with pixel-aligned methods on DL3DV-Benchmark.}
  AnySplat~\cite{jiang2025anysplat} uses its pose-free configuration, while CoReSplat, DepthSplat~\cite{xu2025depthsplat}, WorldMirror 2.0~\cite{team2026hy}, and InfiniSplat v2~\cite{hu2026infinisplat} use ground-truth cameras.
  Rows 3, 7, and 8 show held-out views. The remaining rows show input views. Red and blue boxes mark the two enlarged regions in each column.}
  \label{fig:supp_pixel_aligned}
\end{figure*}

\begin{figure*}[p]
  \centering
  \includegraphics[width=\textwidth,height=0.90\textheight,keepaspectratio]{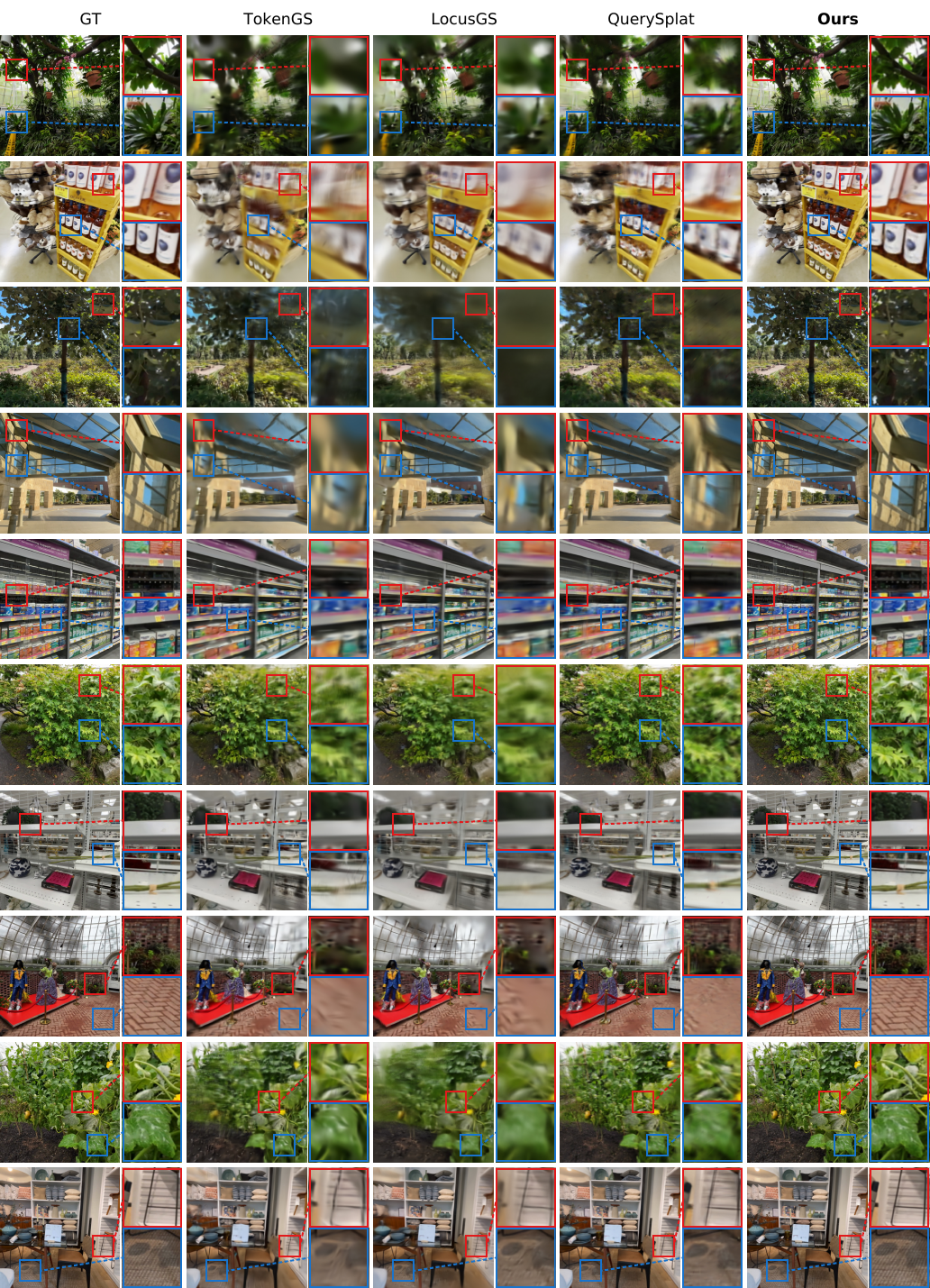}
  \caption{\textbf{Qualitative comparison with query-based methods on DL3DV-Benchmark.}
  QuerySplat~\cite{li2026querysplat} uses its pose-free configuration, while CoReSplat, TokenGS~\cite{ren2026tokengs}, and LocusGS~\cite{li2026locusgs} use ground-truth cameras.
  Rows 8 and 10 show held-out views. The remaining rows show input views. Red and blue boxes mark the two enlarged regions in each column.}
  \label{fig:supp_query_based}
\end{figure*}

\noindent\textbf{Qualitative comparisons.}
Figures~\ref{fig:supp_pixel_aligned} and~\ref{fig:supp_query_based} compare
CoReSplat with pixel-aligned and query-based methods, respectively. AnySplat
and QuerySplat use their pose-free configurations, while CoReSplat and the
remaining methods use ground-truth cameras. The enlarged crops allow direct
comparison of edge sharpness and texture detail across methods.

\begingroup
\newcommand{\mainmethod}[2]{\mbox{#1~{\color{black!55}[#2]}}}
\newcommand{\viewresultstable}[4]{%
\begin{table*}[p]
  \centering
  \setlength{\fboxsep}{1pt}
  \caption{#1}
  \label{tab:#2}
  \vspace{-6pt}
  \begingroup
  \small
  \setlength{\tabcolsep}{1.5pt}
  \renewcommand{\arraystretch}{1.0}
  \setlength{\aboverulesep}{0.3ex}
  \setlength{\belowrulesep}{0.3ex}
  \begin{tabularx}{\textwidth}{@{}lc>{\centering\arraybackslash}p{1.4cm}*{9}{>{\centering\arraybackslash}X}}
    \toprule
    \multirow{2}{*}[-0.3ex]{Method} & \multirow{2}{*}[-0.5ex]{\shortstack{Pose-\\free}} & \multirow{2}{*}[-0.5ex]{\makebox[1.4cm][c]{\shortstack{Gaussian\\Position}}} & \multicolumn{3}{c}{#3}
           & \multicolumn{3}{c}{Interpolation}
           & \multicolumn{3}{c}{Extrapolation} \\
    \cmidrule(lr){4-6}\cmidrule(lr){7-9}\cmidrule(lr){10-12}
    & & & PSNR$\uparrow$ & SSIM$\uparrow$ & LPIPS$\downarrow$
    & PSNR$\uparrow$ & SSIM$\uparrow$ & LPIPS$\downarrow$
    & PSNR$\uparrow$ & SSIM$\uparrow$ & LPIPS$\downarrow$ \\
    \midrule
    #4
    \bottomrule
  \end{tabularx}
  \endgroup
\end{table*}}

\viewresultstable{\textbf{Full-image evaluation on DL3DV-Benchmark with 2 context views.}
  We report reconstruction scores for the context views and synthesis scores for held-out views across eight samples per scene (1,120 context sets).
  Target-view scores are averaged separately for frames inside the context interval (interpolation) and frames outside it (extrapolation).
  Colors mark \colorbox{rankfirst}{first}, \colorbox{ranksecond}{second}, and \colorbox{rankthird}{third} place in each metric column, with separate rankings for pose-free methods and methods using ground-truth cameras.}
{full_2}{Input}{
    \mainmethod{AnySplat~\cite{jiang2025anysplat}}{SIGGRAPH Asia25} & $\checkmark$ & ray depth & 21.19 & 0.6703 & 0.2106 & 16.10 & 0.4322 & 0.4399 & 15.63 & 0.4324 & 0.4721 \\
    \mainmethod{WorldMirror 2.0~\cite{team2026hy}}{arXiv26.04} & $\checkmark$ & ray depth & \rankthird{23.51} & 0.7853 & \ranksecond{0.1567} & 18.38 & 0.5715 & 0.3363 & 17.23 & 0.5479 & 0.3886 \\
    \mainmethod{InfiniSplat v2~\cite{hu2026infinisplat}}{arXiv26.10} & $\checkmark$ & ray depth & 23.12 & \rankthird{0.7873} & \rankthird{0.1872} & \rankthird{18.86} & \rankthird{0.6169} & \rankthird{0.3348} & \rankthird{17.74} & \rankthird{0.5933} & \rankthird{0.3841} \\
    \mainmethod{QuerySplat~\cite{li2026querysplat}}{arXiv26.08} & $\checkmark$ & 3D global & \ranksecond{26.93} & \ranksecond{0.8248} & 0.2234 & \rankfirst{21.38} & \ranksecond{0.6691} & \ranksecond{0.3223} & \rankfirst{19.76} & \ranksecond{0.6305} & \ranksecond{0.3744} \\
    CoReSplat (ours) & $\checkmark$ & 3D offset & \rankfirst{29.30} & \rankfirst{0.8922} & \rankfirst{0.1101} & \ranksecond{21.28} & \rankfirst{0.6704} & \rankfirst{0.2716} & \ranksecond{19.75} & \rankfirst{0.6346} & \rankfirst{0.3245} \\
    \midrule
    \mainmethod{DepthSplat~\cite{xu2025depthsplat}}{CVPR25} & $\times$ & ray depth & 24.12 & 0.8398 & \rankthird{0.1648} & 19.43 & 0.6451 & \rankthird{0.3231} & 18.10 & 0.6171 & \rankthird{0.3757} \\
    \mainmethod{WorldMirror 2.0~\cite{team2026hy}}{arXiv26.04} & $\times$ & ray depth & 25.32 & \ranksecond{0.8805} & \ranksecond{0.1270} & 19.34 & \rankthird{0.6609} & \ranksecond{0.3059} & 18.00 & \rankthird{0.6326} & \ranksecond{0.3593} \\
    \mainmethod{InfiniSplat v2~\cite{hu2026infinisplat}}{arXiv26.10} & $\times$ & ray depth & 24.29 & \rankthird{0.8509} & 0.1666 & 19.15 & 0.6436 & 0.3266 & 17.99 & 0.6203 & 0.3762 \\
    \mainmethod{TokenGS~\cite{ren2026tokengs}}{CVPR26 highlight} & $\times$ & 3D global & \ranksecond{26.01} & 0.7989 & 0.3032 & \rankthird{20.55} & 0.6531 & 0.4228 & \rankthird{19.36} & 0.6268 & 0.4550 \\
    \mainmethod{LocusGS~\cite{li2026locusgs}}{arXiv26.08} & $\times$ & 3D offset & \rankthird{25.67} & 0.7899 & 0.3078 & \ranksecond{20.97} & \ranksecond{0.6718} & 0.4043 & \ranksecond{19.74} & \ranksecond{0.6438} & 0.4373 \\
    CoReSplat (ours) & $\times$ & 3D offset & \rankfirst{31.54} & \rankfirst{0.9360} & \rankfirst{0.0991} & \rankfirst{22.93} & \rankfirst{0.7643} & \rankfirst{0.2453} & \rankfirst{21.25} & \rankfirst{0.7294} & \rankfirst{0.2961} \\
}

\viewresultstable{\textbf{Full-image evaluation on DL3DV-Benchmark with 4 context views.}
  We report reconstruction scores for the context views and synthesis scores for held-out views across eight samples per scene (1,120 context sets).
  Target-view scores are averaged separately for frames inside the context interval (interpolation) and frames outside it (extrapolation).
  Colors mark \colorbox{rankfirst}{first}, \colorbox{ranksecond}{second}, and \colorbox{rankthird}{third} place in each metric column, with separate rankings for pose-free methods and methods using ground-truth cameras.}
{full_4}{Input}{
    \mainmethod{AnySplat~\cite{jiang2025anysplat}}{SIGGRAPH Asia25} & $\checkmark$ & ray depth & 20.05 & 0.6223 & 0.2655 & 17.01 & 0.4643 & 0.4030 & 15.08 & 0.4241 & 0.5183 \\
    \mainmethod{WorldMirror 2.0~\cite{team2026hy}}{arXiv26.04} & $\checkmark$ & ray depth & \rankthird{22.85} & 0.7605 & \ranksecond{0.1916} & 19.74 & 0.6238 & 0.2953 & 16.47 & 0.5307 & \rankthird{0.4369} \\
    \mainmethod{InfiniSplat v2~\cite{hu2026infinisplat}}{arXiv26.10} & $\checkmark$ & ray depth & 22.79 & \rankthird{0.7900} & \rankthird{0.1970} & \rankthird{19.95} & \rankthird{0.6626} & \rankthird{0.2942} & \rankthird{16.63} & \rankthird{0.5571} & 0.4377 \\
    \mainmethod{QuerySplat~\cite{li2026querysplat}}{arXiv26.08} & $\checkmark$ & 3D global & \ranksecond{25.96} & \ranksecond{0.8035} & 0.2418 & \ranksecond{22.90} & \ranksecond{0.7192} & \ranksecond{0.2920} & \ranksecond{18.56} & \ranksecond{0.6037} & \ranksecond{0.4270} \\
    CoReSplat (ours) & $\checkmark$ & 3D offset & \rankfirst{28.17} & \rankfirst{0.8774} & \rankfirst{0.1357} & \rankfirst{23.12} & \rankfirst{0.7358} & \rankfirst{0.2291} & \rankfirst{18.86} & \rankfirst{0.6226} & \rankfirst{0.3743} \\
    \midrule
    \mainmethod{DepthSplat~\cite{xu2025depthsplat}}{CVPR25} & $\times$ & ray depth & 23.92 & \rankthird{0.8321} & \rankthird{0.1709} & 21.01 & 0.7119 & \rankthird{0.2683} & 16.97 & 0.5753 & 0.4334 \\
    \mainmethod{WorldMirror 2.0~\cite{team2026hy}}{arXiv26.04} & $\times$ & ray depth & 24.26 & \ranksecond{0.8416} & \ranksecond{0.1619} & 20.93 & \rankthird{0.7174} & \ranksecond{0.2611} & 16.95 & \rankthird{0.5888} & \ranksecond{0.4147} \\
    \mainmethod{InfiniSplat v2~\cite{hu2026infinisplat}}{arXiv26.10} & $\times$ & ray depth & 23.32 & 0.8207 & 0.1864 & 20.35 & 0.6943 & 0.2830 & 16.80 & 0.5775 & \rankthird{0.4306} \\
    \mainmethod{TokenGS~\cite{ren2026tokengs}}{CVPR26 highlight} & $\times$ & 3D global & \rankthird{25.00} & 0.7670 & 0.3287 & \rankthird{22.13} & 0.6960 & 0.3838 & \rankthird{18.02} & 0.5862 & 0.5000 \\
    \mainmethod{LocusGS~\cite{li2026locusgs}}{arXiv26.08} & $\times$ & 3D offset & \ranksecond{25.35} & 0.7841 & 0.3011 & \ranksecond{23.07} & \ranksecond{0.7341} & 0.3414 & \ranksecond{18.70} & \ranksecond{0.6187} & 0.4660 \\
    CoReSplat (ours) & $\times$ & 3D offset & \rankfirst{29.34} & \rankfirst{0.9054} & \rankfirst{0.1285} & \rankfirst{24.70} & \rankfirst{0.8084} & \rankfirst{0.2093} & \rankfirst{19.61} & \rankfirst{0.6791} & \rankfirst{0.3581} \\
}

\viewresultstable{\textbf{Full-image evaluation on DL3DV-Benchmark with 12 context views.}
  We report reconstruction scores for the context views and synthesis scores for held-out views across eight samples per scene (1,120 context sets).
  Target-view scores are averaged separately for frames inside the context interval (interpolation) and frames outside it (extrapolation).
  Colors mark \colorbox{rankfirst}{first}, \colorbox{ranksecond}{second}, and \colorbox{rankthird}{third} place in each metric column, with separate rankings for pose-free methods and methods using ground-truth cameras.}
{full_12}{Input}{
    \mainmethod{AnySplat~\cite{jiang2025anysplat}}{SIGGRAPH Asia25} & $\checkmark$ & ray depth & 19.33 & 0.6016 & 0.3174 & 17.96 & 0.5178 & 0.3754 & 14.89 & 0.4305 & 0.5398 \\
    \mainmethod{WorldMirror 2.0~\cite{team2026hy}}{arXiv26.04} & $\checkmark$ & ray depth & \rankthird{22.22} & 0.7341 & \ranksecond{0.2260} & \rankthird{20.76} & 0.6636 & \ranksecond{0.2706} & \rankthird{16.12} & 0.5229 & \ranksecond{0.4613} \\
    \mainmethod{InfiniSplat v2~\cite{hu2026infinisplat}}{arXiv26.10} & $\checkmark$ & ray depth & 21.91 & \ranksecond{0.7658} & \rankthird{0.2270} & 20.63 & \rankthird{0.6912} & \rankthird{0.2733} & 16.04 & \rankthird{0.5369} & 0.4699 \\
    \mainmethod{QuerySplat~\cite{li2026querysplat}}{arXiv26.08} & $\checkmark$ & 3D global & \ranksecond{24.48} & \rankthird{0.7584} & 0.2802 & \ranksecond{23.39} & \ranksecond{0.7293} & 0.2977 & \ranksecond{17.71} & \ranksecond{0.5791} & \rankthird{0.4685} \\
    CoReSplat (ours) & $\checkmark$ & 3D offset & \rankfirst{26.86} & \rankfirst{0.8476} & \rankfirst{0.1706} & \rankfirst{24.58} & \rankfirst{0.7841} & \rankfirst{0.2083} & \rankfirst{18.22} & \rankfirst{0.6106} & \rankfirst{0.4086} \\
    \midrule
    \mainmethod{DepthSplat~\cite{xu2025depthsplat}}{CVPR25} & $\times$ & ray depth & 21.27 & 0.7532 & 0.2480 & 20.46 & 0.7025 & 0.2880 & 15.92 & 0.5274 & 0.4987 \\
    \mainmethod{WorldMirror 2.0~\cite{team2026hy}}{arXiv26.04} & $\times$ & ray depth & \rankthird{23.47} & \ranksecond{0.8098} & \ranksecond{0.1931} & 22.11 & \ranksecond{0.7549} & \ranksecond{0.2326} & 16.49 & \rankthird{0.5710} & \ranksecond{0.4406} \\
    \mainmethod{InfiniSplat v2~\cite{hu2026infinisplat}}{arXiv26.10} & $\times$ & ray depth & 22.12 & \rankthird{0.7797} & \rankthird{0.2215} & 21.02 & 0.7217 & \rankthird{0.2628} & 16.17 & 0.5546 & \rankthird{0.4636} \\
    \mainmethod{TokenGS~\cite{ren2026tokengs}}{CVPR26 highlight} & $\times$ & 3D global & 23.39 & 0.7151 & 0.3768 & \rankthird{22.41} & 0.6921 & 0.3953 & \rankthird{17.08} & 0.5562 & 0.5400 \\
    \mainmethod{LocusGS~\cite{li2026locusgs}}{arXiv26.08} & $\times$ & 3D offset & \ranksecond{24.29} & 0.7537 & 0.3293 & \ranksecond{23.47} & \rankthird{0.7366} & 0.3436 & \ranksecond{17.79} & \ranksecond{0.5911} & 0.5032 \\
    CoReSplat (ours) & $\times$ & 3D offset & \rankfirst{27.57} & \rankfirst{0.8677} & \rankfirst{0.1649} & \rankfirst{25.76} & \rankfirst{0.8276} & \rankfirst{0.1961} & \rankfirst{18.71} & \rankfirst{0.6487} & \rankfirst{0.3971} \\
}

\viewresultstable{\textbf{Depth-masked evaluation on DL3DV-Benchmark with 2 context views.}
  Context scores use full images. For targets, we fill pixels outside the depth-consistent mask with the same gray in the rendering and reference before scoring.
  After excluding empty masks, we score 4,157 interpolation and 4,795 extrapolation targets.
  Colors mark \colorbox{rankfirst}{first}, \colorbox{ranksecond}{second}, and \colorbox{rankthird}{third} place in each metric column, with separate rankings for pose-free methods and methods using ground-truth cameras.}
{masked_2}{Input (full image)}{
    \mainmethod{AnySplat~\cite{jiang2025anysplat}}{SIGGRAPH Asia25} & $\checkmark$ & ray depth & 21.19 & 0.6703 & 0.2106 & 17.49 & 0.5244 & 0.3356 & 17.95 & 0.5754 & 0.3017 \\
    \mainmethod{WorldMirror 2.0~\cite{team2026hy}}{arXiv26.04} & $\checkmark$ & ray depth & \rankthird{23.51} & 0.7853 & \ranksecond{0.1567} & 20.42 & 0.6604 & \ranksecond{0.2313} & 20.63 & 0.6863 & \ranksecond{0.2144} \\
    \mainmethod{InfiniSplat v2~\cite{hu2026infinisplat}}{arXiv26.10} & $\checkmark$ & ray depth & 23.12 & \rankthird{0.7873} & \rankthird{0.1872} & \rankthird{20.80} & \rankthird{0.7011} & 0.2319 & \rankthird{20.94} & \rankthird{0.7242} & \rankthird{0.2155} \\
    \mainmethod{QuerySplat~\cite{li2026querysplat}}{arXiv26.08} & $\checkmark$ & 3D global & \ranksecond{26.93} & \ranksecond{0.8248} & 0.2234 & \rankfirst{23.11} & \ranksecond{0.7450} & \rankthird{0.2316} & \ranksecond{22.85} & \ranksecond{0.7529} & 0.2208 \\
    CoReSplat (ours) & $\checkmark$ & 3D offset & \rankfirst{29.30} & \rankfirst{0.8922} & \rankfirst{0.1101} & \ranksecond{23.11} & \rankfirst{0.7474} & \rankfirst{0.1822} & \rankfirst{23.04} & \rankfirst{0.7574} & \rankfirst{0.1739} \\
    \midrule
    \mainmethod{DepthSplat~\cite{xu2025depthsplat}}{CVPR25} & $\times$ & ray depth & 24.12 & 0.8398 & \rankthird{0.1648} & 21.41 & 0.7286 & 0.2238 & 21.53 & 0.7495 & 0.2079 \\
    \mainmethod{WorldMirror 2.0~\cite{team2026hy}}{arXiv26.04} & $\times$ & ray depth & 25.32 & \ranksecond{0.8805} & \ranksecond{0.1270} & 21.79 & \ranksecond{0.7479} & \ranksecond{0.1997} & 21.98 & \ranksecond{0.7685} & \ranksecond{0.1837} \\
    \mainmethod{InfiniSplat v2~\cite{hu2026infinisplat}}{arXiv26.10} & $\times$ & ray depth & 24.29 & \rankthird{0.8509} & 0.1666 & 21.17 & 0.7269 & \rankthird{0.2237} & 21.33 & 0.7502 & \rankthird{0.2075} \\
    \mainmethod{TokenGS~\cite{ren2026tokengs}}{CVPR26 highlight} & $\times$ & 3D global & \ranksecond{26.01} & 0.7989 & 0.3032 & \rankthird{22.24} & 0.7298 & 0.3149 & \rankthird{22.29} & 0.7487 & 0.2858 \\
    \mainmethod{LocusGS~\cite{li2026locusgs}}{arXiv26.08} & $\times$ & 3D offset & \rankthird{25.67} & 0.7899 & 0.3078 & \ranksecond{22.72} & \rankthird{0.7469} & 0.2983 & \ranksecond{22.77} & \rankthird{0.7635} & 0.2702 \\
    CoReSplat (ours) & $\times$ & 3D offset & \rankfirst{31.54} & \rankfirst{0.9360} & \rankfirst{0.0991} & \rankfirst{25.26} & \rankfirst{0.8368} & \rankfirst{0.1560} & \rankfirst{25.33} & \rankfirst{0.8463} & \rankfirst{0.1458} \\
}

\viewresultstable{\textbf{Depth-masked evaluation on DL3DV-Benchmark with 4 context views.}
  Context views are scored on full images. For each target view, we fill pixels outside the depth-consistent mask with the same gray value in the rendering and reference image before computing all three metrics.
  After excluding empty masks, we score 3,485 interpolation and 5,471 extrapolation targets.
  Colors mark \colorbox{rankfirst}{first}, \colorbox{ranksecond}{second}, and \colorbox{rankthird}{third} place in each metric column, with separate rankings for pose-free methods and methods using ground-truth cameras.}
{masked_4}{Input (full image)}{
    \mainmethod{AnySplat~\cite{jiang2025anysplat}}{SIGGRAPH Asia25} & $\checkmark$ & ray depth & 20.05 & 0.6223 & 0.2655 & 17.72 & 0.5105 & 0.3460 & 18.01 & 0.5982 & 0.3064 \\
    \mainmethod{WorldMirror 2.0~\cite{team2026hy}}{arXiv26.04} & $\checkmark$ & ray depth & \rankthird{22.85} & 0.7605 & \ranksecond{0.1916} & 20.87 & 0.6683 & \ranksecond{0.2373} & \rankthird{20.51} & 0.6997 & \ranksecond{0.2225} \\
    \mainmethod{InfiniSplat v2~\cite{hu2026infinisplat}}{arXiv26.10} & $\checkmark$ & ray depth & 22.79 & \rankthird{0.7900} & \rankthird{0.1970} & \rankthird{21.00} & \rankthird{0.7052} & \rankthird{0.2378} & 20.43 & \rankthird{0.7202} & \rankthird{0.2269} \\
    \mainmethod{QuerySplat~\cite{li2026querysplat}}{arXiv26.08} & $\checkmark$ & 3D global & \ranksecond{25.96} & \ranksecond{0.8035} & 0.2418 & \ranksecond{23.81} & \ranksecond{0.7566} & 0.2426 & \ranksecond{22.48} & \ranksecond{0.7590} & 0.2270 \\
    CoReSplat (ours) & $\checkmark$ & 3D offset & \rankfirst{28.17} & \rankfirst{0.8774} & \rankfirst{0.1357} & \rankfirst{24.14} & \rankfirst{0.7737} & \rankfirst{0.1809} & \rankfirst{23.13} & \rankfirst{0.7770} & \rankfirst{0.1782} \\
    \midrule
    \mainmethod{DepthSplat~\cite{xu2025depthsplat}}{CVPR25} & $\times$ & ray depth & 23.92 & \rankthird{0.8321} & \rankthird{0.1709} & 22.13 & 0.7533 & \rankthird{0.2144} & 21.04 & 0.7412 & 0.2231 \\
    \mainmethod{WorldMirror 2.0~\cite{team2026hy}}{arXiv26.04} & $\times$ & ray depth & 24.26 & \ranksecond{0.8416} & \ranksecond{0.1619} & 22.30 & \rankthird{0.7608} & \ranksecond{0.2026} & 21.39 & \rankthird{0.7559} & \ranksecond{0.1995} \\
    \mainmethod{InfiniSplat v2~\cite{hu2026infinisplat}}{arXiv26.10} & $\times$ & ray depth & 23.32 & 0.8207 & 0.1864 & 21.48 & 0.7363 & 0.2265 & 20.72 & 0.7397 & \rankthird{0.2197} \\
    \mainmethod{TokenGS~\cite{ren2026tokengs}}{CVPR26 highlight} & $\times$ & 3D global & \rankthird{25.00} & 0.7670 & 0.3287 & \rankthird{23.08} & 0.7345 & 0.3252 & \rankthird{21.80} & 0.7425 & 0.2870 \\
    \mainmethod{LocusGS~\cite{li2026locusgs}}{arXiv26.08} & $\times$ & 3D offset & \ranksecond{25.35} & 0.7841 & 0.3011 & \ranksecond{24.07} & \ranksecond{0.7709} & 0.2850 & \ranksecond{22.69} & \ranksecond{0.7706} & 0.2567 \\
    CoReSplat (ours) & $\times$ & 3D offset & \rankfirst{29.34} & \rankfirst{0.9054} & \rankfirst{0.1285} & \rankfirst{25.96} & \rankfirst{0.8443} & \rankfirst{0.1612} & \rankfirst{24.44} & \rankfirst{0.8301} & \rankfirst{0.1622} \\
}

\viewresultstable{\textbf{Depth-masked evaluation on DL3DV-Benchmark with 12 context views.}
  Context views are scored on full images. For each target view, we fill pixels outside the depth-consistent mask with the same gray value in the rendering and reference image before computing all three metrics.
  After excluding empty masks, we score 2,914 interpolation and 6,039 extrapolation targets.
  Colors mark \colorbox{rankfirst}{first}, \colorbox{ranksecond}{second}, and \colorbox{rankthird}{third} place in each metric column, with separate rankings for pose-free methods and methods using ground-truth cameras.}
{masked_12}{Input (full image)}{
    \mainmethod{AnySplat~\cite{jiang2025anysplat}}{SIGGRAPH Asia25} & $\checkmark$ & ray depth & 19.33 & 0.6016 & 0.3174 & 18.18 & 0.5301 & 0.3572 & 17.82 & 0.6020 & 0.3233 \\
    \mainmethod{WorldMirror 2.0~\cite{team2026hy}}{arXiv26.04} & $\checkmark$ & ray depth & \rankthird{22.22} & 0.7341 & \ranksecond{0.2260} & \rankthird{21.11} & 0.6756 & \ranksecond{0.2522} & \rankthird{20.02} & 0.6912 & \ranksecond{0.2429} \\
    \mainmethod{InfiniSplat v2~\cite{hu2026infinisplat}}{arXiv26.10} & $\checkmark$ & ray depth & 21.91 & \ranksecond{0.7658} & \rankthird{0.2270} & 20.93 & \rankthird{0.7026} & \rankthird{0.2554} & 19.62 & \rankthird{0.7001} & \rankthird{0.2531} \\
    \mainmethod{QuerySplat~\cite{li2026querysplat}}{arXiv26.08} & $\checkmark$ & 3D global & \ranksecond{24.48} & \rankthird{0.7584} & 0.2802 & \ranksecond{23.65} & \ranksecond{0.7396} & 0.2811 & \ranksecond{21.52} & \ranksecond{0.7373} & 0.2567 \\
    CoReSplat (ours) & $\checkmark$ & 3D offset & \rankfirst{26.86} & \rankfirst{0.8476} & \rankfirst{0.1706} & \rankfirst{24.89} & \rankfirst{0.7940} & \rankfirst{0.1932} & \rankfirst{22.51} & \rankfirst{0.7683} & \rankfirst{0.2005} \\
    \midrule
    \mainmethod{DepthSplat~\cite{xu2025depthsplat}}{CVPR25} & $\times$ & ray depth & 21.27 & 0.7532 & 0.2480 & 20.75 & 0.7133 & 0.2707 & 19.55 & 0.6951 & 0.2806 \\
    \mainmethod{WorldMirror 2.0~\cite{team2026hy}}{arXiv26.04} & $\times$ & ray depth & \rankthird{23.47} & \ranksecond{0.8098} & \ranksecond{0.1931} & 22.53 & \ranksecond{0.7666} & \ranksecond{0.2141} & 20.68 & \rankthird{0.7380} & \ranksecond{0.2217} \\
    \mainmethod{InfiniSplat v2~\cite{hu2026infinisplat}}{arXiv26.10} & $\times$ & ray depth & 22.12 & \rankthird{0.7797} & \rankthird{0.2215} & 21.34 & 0.7329 & \rankthird{0.2448} & 19.84 & 0.7171 & \rankthird{0.2468} \\
    \mainmethod{TokenGS~\cite{ren2026tokengs}}{CVPR26 highlight} & $\times$ & 3D global & 23.39 & 0.7151 & 0.3768 & \rankthird{22.68} & 0.7027 & 0.3750 & \rankthird{20.75} & 0.7146 & 0.3173 \\
    \mainmethod{LocusGS~\cite{li2026locusgs}}{arXiv26.08} & $\times$ & 3D offset & \ranksecond{24.29} & 0.7537 & 0.3293 & \ranksecond{23.74} & \rankthird{0.7466} & 0.3243 & \ranksecond{21.64} & \ranksecond{0.7452} & 0.2843 \\
    CoReSplat (ours) & $\times$ & 3D offset & \rankfirst{27.57} & \rankfirst{0.8677} & \rankfirst{0.1649} & \rankfirst{26.12} & \rankfirst{0.8371} & \rankfirst{0.1811} & \rankfirst{23.37} & \rankfirst{0.8042} & \rankfirst{0.1895} \\
}
\endgroup

\clearpage
\clearpage

\section{Implementation Details}
\label{sec:appendix_implementation}
\label{sec:appendix_training}

\noindent\textbf{Model architecture.}
CoReSplat uses $N=8192$ query tokens of width 2048 and predicts $K=64$
Gaussians per query. The geometry and appearance decoders contain 12 and 6
Transformer blocks, respectively, each with 16 attention heads and an MLP
hidden width of 8192. A frozen VGGT-$\Omega$ backbone~\cite{wang2026vggt}
processes $512\times512$ images. The geometry decoder uses features fused
from backbone layers 4, 11, 17, and 23. As in
QuerySplat~\cite{li2026querysplat}, the appearance decoder adds learned
appearance embeddings to the tokens produced by the geometry decoder.

\noindent\textbf{Scaffold initialization.}
To make scaffold initialization more robust in scenes with visible sky, we
assign sky pixels a common depth before back-projecting image samples into 3D.
We identify sky pixels by thresholding the raw scores of a frozen Depth
Anything 3 metric-sky head~\cite{lin2025depth} at 0.3 and resize the binary
mask with nearest-neighbor interpolation. Then we set sky depth to the scene's
99th percentile of finite positive non-sky depths, capped at 200, and use
200 if no such depths are available. ACS samples depth and RGB at the center
of each $4\times4$ image cell. We discard cells with invalid depth or with
$(D_{\max}-D_{\min})/D_{\min}>1$, where the extrema are taken within the
cell. We back-project each retained depth sample and associate the resulting
3D candidate with its sampled color. For each candidate, we find the nearest
selected anchor in Euclidean distance and measure their angular separation
from each context camera. At each step, ACS selects the candidate with the
largest such angle over all context cameras.

\noindent\textbf{Rotary encodings.}
SRGA uses global 3D positions for query self-attention and camera-local unit
directions for query--image attention. A geometry query uses its scaffold
position, and the corresponding appearance query uses the mean of its $K$
decoded Gaussian centers. Each rotary frequency uses one pair of channels
per coordinate axis, or six channels across the three axes. A head of
dimension $d$ therefore supports $\lfloor d/6\rfloor$ frequencies per axis,
logarithmically spaced from 1 to 64. Any remaining channels pass through
the rotary encoding unchanged. We compute positional encodings in FP32. The angular
bias adds $\beta(\mathbf d^\top\mathbf r-1)$ to the cross-attention score,
where $\mathbf d$ points from the camera to the query, $\mathbf r$ is the
image token's unit viewing ray, and the bias strength is fixed at $\beta=2$.

\noindent\textbf{Rendering.}
We render with gsplat~\cite{ye2025gsplat} using a gray background and near
and far clipping planes at 0.025 and 125 in scene depth units, respectively.

\noindent\textbf{Training data and views.}
After excluding invalid scenes and holding out the 140 benchmark scenes, we
train on 9,562 DL3DV scenes. Each sample contains eight target views and
$V$ context views, with $V$ drawn from the feasible counts in
$\{2,\ldots,12\}$ with probability proportional to $V^{-1/2}$. The angular
sampler measures the context span along the camera trajectory and limits the
context window to 60 frames. For $V=4$, as the requested span increases from
$30^\circ$ to $60^\circ$, the target sampling window extends linearly from
$10^\circ$ to $40^\circ$ beyond each end of the context interval. For other
values of $V$, we scale both ranges by $\sqrt{V/4}$. We shorten the
extensions when necessary to fit the sequence and sample target frames
without replacement from the expanded window, excluding the context frames.
When the available angular span is insufficient, the sampler falls back to
frame-based intervals.

\noindent\textbf{Optimization.}
We initialize the reconstruction decoders from QuerySplat's released
8192-query checkpoint~\cite{li2026querysplat} and optimize them with
AdamW~\cite{loshchilov2018decoupled} using $(\beta_1,\beta_2)=(0.9,0.95)$
and weight decay 0.05. Training uses BF16 mixed precision and clips the
gradient norm to 1.0. We warm up the learning rate to $10^{-4}$ over the first
4,000 steps and apply cosine decay through step 400,000. Both camera settings
use this final checkpoint.

\noindent\textbf{Depth-consistent masks.}
To identify target pixels supported by the context views, we predict depths
and cameras jointly for the context and target images with the frozen
backbone~\cite{hu2026infinisplat}. We apply the sky-depth assignment
described above and align the depths to the reconstruction frame.
We back-project each target pixel to 3D and project the resulting point
into each context view. For an in-frame projection, let $z$ be the point's
depth in the context camera and $D$ the context depth at the projected
location. The context view supports the target pixel if the projection falls
on a sky pixel or if the projected depth satisfies
\begin{equation}
  |z-D|\leq\max(0.03,0.01D).
  \label{eq:appendix_depth_support}
\end{equation}
We take the union of support across context views, apply $9\times9$
morphological closing, and fill enclosed holes of at most 2048 pixels.
The mask admits only dataset-valid pixels with finite depth in the
reconstruction frame.

\noindent\textbf{Visibility regularization.}
A Gaussian center incurs a penalty only if it lies outside every context
and target camera frustum. For center $g$ in view $t$, let $(x,y,z)$ be
its camera coordinates and set $q=\max(|z|,z_{\mathrm n})$. With focal
lengths $(f_x,f_y)$, principal point $(c_x,c_y)$, and image size $W\times H$,
we compute the normalized image coordinates
\[
  u=\frac{2}{W}\left(f_x\frac{x}{q}+c_x\right)-1,\qquad
  v=\frac{2}{H}\left(f_y\frac{y}{q}+c_y\right)-1.
\]
With $[a]_+=\max(a,0)$ and clipping depths
$(z_{\mathrm n},z_{\mathrm f})=(0.025,125)$, the per-view penalty is
\begin{equation}
  \begin{aligned}
    \ell_{gt} &= [|u|-1]_+ + [|v|-1]_+ \\
      &\quad + \frac{[z_{\mathrm n}-z]_+}{z_{\mathrm n}}
             + \frac{[z-z_{\mathrm f}]_+}{z_{\mathrm f}} .
  \end{aligned}
  \label{eq:appendix_frustum_penalty}
\end{equation}
For each center, we take the smallest penalty over views and cap it at
one. Averaging over the $NK$ centers gives the final visibility loss for
the reconstructed scene
\begin{equation}
  \mathcal L_{\mathrm{vis}}
  = \frac{1}{NK}\sum_{g=1}^{NK}\min\!\left(1,\min_t \ell_{gt}\right).
  \label{eq:appendix_visibility_loss}
\end{equation}

\section{Ablation Details}

The scaffold sampling, attention encoding, and offset parameterization
ablations use 8,192 queries and ground-truth cameras. All variants share
one four-view context set and eight targets per benchmark scene. We train each variant from the same pretrained
initialization for 50,000 steps with a batch size of one and 500 warm-up steps.

\subsection{Scaffold Sampling Ablations}
\label{sec:appendix_sampling}

\noindent\textbf{Candidate construction.}
ACS and entropy-guided ACS share the same candidates, obtained by
back-projecting the centers of $4\times4$ image cells in each context view
(Section~\ref{sec:appendix_implementation}). Uniform and entropy sampling
instead build a triangle mesh from each context depth map, sample locations
on its surface, and pool the resulting 3D points across views in the common
coordinate frame used for scene reconstruction.

\noindent\textbf{Uniform spatial sampling.}
We apply Euclidean farthest-point sampling to voxel representatives,
selecting sky and non-sky anchors separately. Each representative is the
candidate point nearest its voxel center. The two grids share a target of
16,384 voxels. If a fraction $p$ of the candidates are sky points and
$0<p<1$, we allocate approximately $0.3p$ of the anchors to sky. Within
each grid, we discard the voxels with the fewest points (20\% for non-sky,
50\% for sky), then remove isolated voxels before selecting anchors.

\noindent\textbf{Entropy sampling.}
We sample voxel representatives without replacement, weighting each
voxel by the mean local image entropy of its candidate points. For each
context image, we quantize grayscale intensity into 32 uniform bins. Let
$\pi_b(\mathbf u)$ be the fraction of pixels in bin $b$ in a $9\times9$
window centered at $\mathbf u$, with replicated padding at image boundaries.
The local entropy at image coordinate $\mathbf u$ is
\begin{equation}
  H(\mathbf u)=-\sum_{b=1}^{32}\pi_b(\mathbf u)\log\pi_b(\mathbf u),
  \qquad 0\log 0=0.
  \label{eq:appendix_entropy}
\end{equation}
We bilinearly interpolate $H$ at each candidate's source-image coordinate
and apply the same point-count and isolation filters used for uniform
spatial sampling.

\noindent\textbf{Entropy-guided ACS.}
Let $w(\mathbf x;\mathcal S)$ be the ACS angular score of candidate
$\mathbf x$ given the selected anchors $\mathcal S$, and let $\mathbf u$
be its location in its source image. At each greedy step, we select the
candidate maximizing $w(\mathbf x;\mathcal S) \times H(\mathbf u)$.

\noindent\textbf{Mixed scaffolds.}
Uniform+Entropy concatenates 4,096 anchors selected by uniform spatial
sampling and 4,096 selected independently by entropy sampling. Uniform+ACS
starts with 4,096 uniform anchors, then adds 4,096 ACS anchors one at a time,
updating the angular scores against the growing set after each new anchor
is added.

\noindent\textbf{Visualization.}
For the scaffold comparison in the main paper, we regenerate each strategy's
initial anchors from the same context images, depth maps, and cameras. The
top row shows every anchor in front of the chosen camera whose projection
falls within the image, including occluded anchors. The bottom row shows the
corresponding input-view renderings saved during evaluation.

\subsection{Attention Encoding Ablations}
\label{sec:appendix_encoding_controls}

\noindent\textbf{Component removal.}
The w/o Ray RoPE variant removes camera-local rotary encoding but retains global RoPE
and the angular bias. The w/o Angular bias variant sets $\beta=0$ while retaining both
rotary encodings. Full SRGA uses both rotary encodings with the bias
strength set to $\beta=2$.

\noindent\textbf{Fourier baseline.}
The Fourier+MLP control replaces both rotary encodings with additive embeddings. It
maps each 3D position to a 39-dimensional feature using six sine/cosine frequencies
from 1 to 64, followed by a $39\mathbin{\to}256\mathbin{\to}2048$ MLP with GELU.
The final layer is zero-initialized and separate MLPs are used for geometry and
appearance. The angular bias remains enabled in both decoders.

\subsection{Offset Parameterization Ablation}
\label{sec:appendix_offset}

\noindent\textbf{Offset ablation.}
The positional-offset ablation changes only the coefficient: the absolute variant
uses $c=0.01$, while the full variant uses nearest-anchor spacing $h_i$. Both use the
same anchors and all other decoding settings.

\subsection{Convergence Analysis}
\label{sec:appendix_convergence}

\noindent\textbf{Training protocol.}
The convergence experiment compares complete QuerySplat~\cite{li2026querysplat},
LocusGS~\cite{li2026locusgs}, and CoReSplat configurations on the DL3DV 1K subset.
All runs use $512\times512$ images, 1024 queries, 64 Gaussians per query, four
context views, eight target views, batch size 1, seed 42, and 50,000 updates. Context
frames are sampled with a frame gap in $[10,20]$ and no additional target extension.
All three methods train their reconstruction modules from scratch with AdamW at a
peak learning rate of $10^{-4}$, cosine decay, and linear warm-up over the
first 1\% of training updates.

CoReSplat uses an L1 RGB term with weights $(1,0.2,0.05,1)$ for RGB, SSIM, VGG
LPIPS, and frustum visibility, respectively. Its Chamfer and opacity-floor terms are
disabled. The QuerySplat baseline uses the same photometric and visibility terms.
Following Li et al.~\cite{li2026querysplat}, we also use bidirectional Chamfer
and opacity-floor regularization for this baseline, with their published initial
weights of 1.0 and 0.1, respectively. The original base training anneals both
weights to zero over 20,000 updates. In our 50,000-update run, we use squared
distances for the Chamfer term and linearly anneal both weights to zero over
the first 10,000 updates. LocusGS retains its MSE photometric objective, SSIM and VGG LPIPS
weights of 0.2 and 0.05, frustum visibility weight 1.0, and anchor-visibility weight
0.1.

\noindent\textbf{Curve processing.}
We compute full-image training PSNR on a common 10-iteration grid and smooth it with
$s_t=0.95s_{t-10}+0.05p_t$. The first value above 15 dB sustained for 21 grid points
occurs at iterations 950, 3,240, and 34,650 for CoReSplat, LocusGS, and QuerySplat,
respectively, giving ratios of $3.41\times$ and $36.47\times$ relative to CoReSplat.

\section{Inference-Time Analysis}
\label{sec:appendix_inference}

\begin{table*}[!t]
  \centering
  \caption{\textbf{Reconstruction latency and peak GPU memory.} We profile
  synthetic $512\times512$ inputs on one NVIDIA RTX PRO 6000 Blackwell Server
  Edition GPU with BF16 mixed precision and a batch size of one. Stage times
  are medians over ten passes after two warm-up passes. Input encoding combines
  VGGT encoding and latent preparation. Total latency sums the unrounded stage
  medians. Peak memory is the maximum GPU memory allocated by PyTorch during
  the timed passes, including the resident model and inputs.}
  \label{tab:appendix_inference_time}
  \small
  \renewcommand{\arraystretch}{1.0}
  \begin{tabular}{@{}cccccccc@{}}
    \toprule
    \multirow{2}{*}[-2pt]{Queries} & \multirow{2}{*}[-2pt]{Views} &
    \multicolumn{5}{c}{Latency (ms)} &
    \multirow{2}{*}[-2.75pt]{\shortstack{Peak memory\\(GiB)}} \\
    \cmidrule(lr){3-7}
    & & Input encoding & Anchor init. & Geometry & Appearance & Total & \\
    \midrule
    \multirow{6}{*}{4,096} & 2 & 52.2 & 57.0 & 51.1 & 24.6 & \textbf{184.9} & 10.42 \\
     & 4 & 80.5 & 83.1 & 58.3 & 27.7 & \textbf{249.6} & 11.23 \\
     & 12 & 238.5 & 216.5 & 86.7 & 42.9 & \textbf{584.6} & 11.92 \\
     & 24 & 585.0 & 448.4 & 129.8 & 65.6 & \textbf{1228.9} & 14.20 \\
     & 36 & 972.2 & 736.0 & 173.0 & 88.0 & \textbf{1969.3} & 17.10 \\
     & 48 & 1430.1 & 953.9 & 215.9 & 110.3 & \textbf{2710.2} & 19.23 \\
    \midrule
    \multirow{6}{*}{8,192} & 2 & 51.1 & 72.7 & 107.2 & 51.0 & \textbf{282.0} & 10.54 \\
     & 4 & 79.2 & 101.7 & 121.2 & 57.9 & \textbf{360.0} & 11.35 \\
     & 12 & 238.1 & 243.9 & 177.9 & 87.3 & \textbf{747.3} & 13.39 \\
     & 24 & 584.9 & 464.5 & 261.5 & 130.1 & \textbf{1441.0} & 17.80 \\
     & 36 & 973.9 & 736.1 & 347.6 & 173.8 & \textbf{2231.4} & 21.93 \\
     & 48 & 1434.8 & 964.9 & 433.1 & 217.3 & \textbf{3050.1} & 25.29 \\
    \bottomrule
  \end{tabular}
\end{table*}

\begin{figure*}[!t]
  \begin{minipage}[t]{\columnwidth}
    \vspace{0pt}
    \centering
    \captionsetup{type=figure,skip=7pt}
    \includegraphics[width=\linewidth]{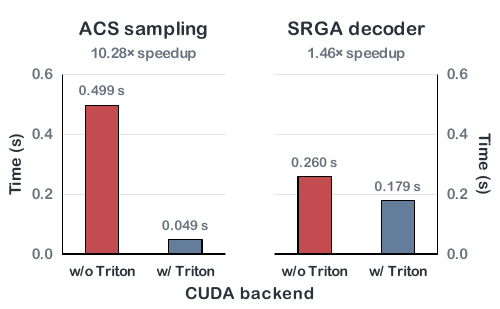}
    \caption{\textbf{Triton acceleration for ACS and SRGA.} Bars show median
    latency, and speedups use the unrounded medians. The left panel times
    candidate construction and greedy anchor selection. Both ACS implementations
    replay a CUDA Graph for selection. The right panel times the full geometry and
    appearance decoder. Both implementations use FlashAttention and differ
    only in how they pack the queries for cross-attention.}
    \label{fig:appendix_acs_srga_timing}
  \end{minipage}\hfill
  \begin{minipage}[t]{\columnwidth}
    \vspace{0pt}
    \centering
    \captionsetup{type=figure,skip=7pt}
    \includegraphics[width=\linewidth]{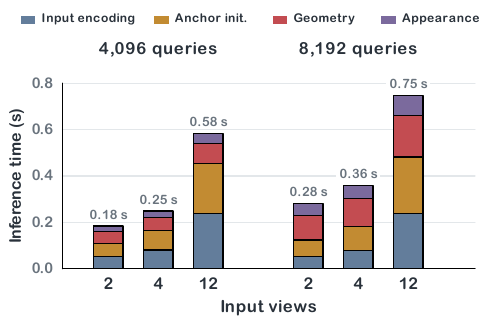}
    \caption{\textbf{Reconstruction latency by stage.} Stacked bars show the
    contributions of input encoding, anchor initialization, and the two
    decoders for 2, 4, and 12 input views at each query budget. Bar heights
    sum the stage medians. Table~\ref{tab:appendix_inference_time} reports
    peak GPU memory and timings for up to 48 views.}
    \label{fig:appendix_inference_time}
  \end{minipage}
\end{figure*}

We time scene reconstruction from input encoding through Gaussian assembly
on one NVIDIA RTX PRO 6000 Blackwell Server Edition GPU. Each measurement
uses $512\times512$ inputs and ten timed passes after two warm-up
passes.

\noindent\textbf{Triton acceleration.}
Figure~\ref{fig:appendix_acs_srga_timing} compares two CUDA implementations
with four input views. ACS constructs 65,536 candidates and greedily selects
8,192 anchors. Replacing the PyTorch selection operators with Triton kernels
speeds up this stage by $10.28\times$. For SRGA, Triton query packing speeds
up the full geometry and appearance decoder by $1.46\times$ with 8,192
queries, using BF16 mixed precision and a batch size of one in both
implementations.

\noindent\textbf{Reconstruction latency by stage.}
Input encoding covers VGGT feature extraction, camera and depth prediction,
and latent preparation. For timing, the anchor initializer receives preset
cameras and a constant depth map. This stage includes DA3 sky segmentation
and sky-depth processing in addition to the ACS operations timed in
Figure~\ref{fig:appendix_acs_srga_timing}.

As the number of input views increases from 2 to 12, input encoding and
anchor initialization account for most of the additional reconstruction
time at both query budgets (Figure~\ref{fig:appendix_inference_time}).
At four views, increasing the query count from 4,096 to 8,192 raises the
combined share of geometry and appearance decoding from $34\%$ to $50\%$.
Table~\ref{tab:appendix_inference_time} extends the measurements to 48 views.

\section{Limitations and Future Work}
\label{sec:appendix_limitations}

\noindent\textbf{1) Anchor allocation.} Angular Coverage Sampling reduces gaps
in image-space coverage, but regions of similar projected size can require
different numbers of anchors. A more flexible sampling rule could preserve
coverage across visible surfaces while assigning more of the fixed budget to
complex regions.
\textbf{2) Texture sharpness.} CoReSplat recovers finer texture detail than
prior query-based methods, though some textures still appear softer than those
produced by leading pixel-aligned methods.
\textbf{3) Geometry correction.} Our decoder refines Gaussian positions
through learned 3D offsets, but the scaffold still relies heavily on multi-view
depths predicted by a frozen backbone. Future work could use cross-view
consistency to identify and correct depth errors before building the scaffold
from the corrected depth estimates.
\par

\end{document}